\documentclass{article}
    \PassOptionsToPackage{numbers, compress}{natbib}

\usepackage[main, final]{neurips_2026}
\usepackage[utf8]{inputenc}
\usepackage[T1]{fontenc}
\usepackage{hyperref}
\usepackage{url}
\usepackage{booktabs}
\usepackage{amsfonts}
\usepackage{nicefrac}
\usepackage{microtype}

\usepackage{pifont}
\usepackage{wrapfig}
\usepackage{amsmath,amsfonts,amssymb,amstext,bm}
\usepackage{amsthm}
\usepackage{algorithmic}
\usepackage{bbm}
\usepackage{multirow}
\usepackage[table]{xcolor}
\usepackage{subcaption}
\usepackage{dashrule}
\usepackage[ruled]{algorithm2e}
\usepackage{enumitem}
\usepackage{tcolorbox}
\usepackage{placeins}
\usepackage{pgfplots}
\usepackage{xspace}
\usepackage{soul}

\usetikzlibrary{patterns,backgrounds}
\usepgfplotslibrary{groupplots}

\newcommand\ascendllm{\text{AscendLLM}\xspace}
\newcommand{\cannbench}{\text{CANNBench}\xspace}

\newcommand{\figref}[1]{Figure~\ref{#1}}
\newcommand{\tabref}[1]{Table~\ref{#1}}
\newcommand{\eqnref}[1]{Eq.~\eqref{#1}}

\definecolor{r_d}{RGB}{162, 0, 037}
\definecolor{r_l}{RGB}{248, 206, 204}
\definecolor{g_d}{RGB}{0, 87, 0}
\definecolor{g_l}{RGB}{213, 232, 212}
\definecolor{b_d}{RGB}{0, 110, 175}
\definecolor{b_l}{RGB}{218, 232, 252}
\definecolor{o_d}{RGB}{180, 101, 4}
\definecolor{o_l}{RGB}{255, 230, 204}

\title{\ascendllm: Agentic Post-Training for Ascend Kernel Generation and Optimization}

\author{Huawei Code Model Team}

\begin{document}

\maketitle

\begin{abstract}
Generating correct and efficient Ascend C kernels remains challenging for large language models (LLMs).
While existing approaches rely on execution feedback for iterative refinement, they rarely capture or reuse the experience accumulated during kernel development.
To address these limitations, we propose an experience-driven post-training framework to improve kernel generation and optimization.
Our framework consists of three components:
(1) We build a \textit{world sandbox} to simulate the kernel development process. It combines parallel search, CPU simulation, and Ascend NPU-based evaluation to generate high-quality kernels and their long-horizon development trajectories.
(2) We introduce a \textit{recursive self-improvement} (RSI) mechanism to reuse kernel development experience. It refines kernel skills using development trajectories and evolves meta-skills to guide skill updates. All updates are validated through controlled evaluation.
(3) We develop a \textit{post-training approach} that learns from
long-horizon kernel development trajectories to build \textbf{\ascendllm}, a domain-specific LLM for Ascend C kernel generation and optimization. First, we use execution feedback to identify and mask incorrect or redundant assistant turns. Then, we apply supervised fine-tuning (SFT) and reinforced fine-tuning (RFT) to improve kernel generation and optimization.
Experimental results on 16 \cannbench tasks across 320 test cases demonstrate the superiority of \ascendllm on Ascend A3 NPUs.
\ascendllm outperforms GLM-5.3 by improving the pass rate from 55.31\% to 100\% and the average speedup from $0.55\times$ to $1.30\times$.
Moreover, without degrading general coding capabilities, \ascendllm transfers positively to Multi-SWE-bench, raising the C++ resolution rate from 55.81\% to 58.91\% with gains on C. Our code and data will be released at \url{https://gitcode.com/HuaweiCodeModelTeam/AscendLLM}.
\end{abstract}

\section{Introduction}
\label{sec:introduction}

Efficient training and inference on Ascend NPUs rely critically on
low-level Ascend C kernels, which require explicit control over compute
tiling, data movement, on-chip memory allocation, and pipeline
synchronization~\cite{cao2026ascendkernelgen,gao2026cannbenchbenchmarkingagent}.
Unlike conventional code generation, kernel development cannot be solved
through static reasoning or single-turn synthesis: compilation,
numerical accuracy, and runtime speedup depend tightly on input shapes,
data types, and hardware limits. For example, double buffering can
overlap data transfer with computation, yet its extra on-chip memory
footprint may invalidate a tiling schedule. Ascend C kernel development
is therefore inherently a long-horizon agentic task, requiring sustained
interaction with compilers, simulators, numerical verifiers, and
hardware profilers across extended rounds of hypothesis testing, code
revision, and rollback.

Recent studies have explored approaches to improving
LLM-based kernel generation and optimization. These approaches
can be divided into two categories: model-centric
post-training and memory-guided agentic search.
Model-centric post-training methods, such as
AscendKernelGen~\cite{cao2026ascendkernelgen},
Kevin~\cite{baronio2026kevin},
CUDA Agent~\cite{dai2026cudaagent}, and
Kernel-Smith~\cite{du2026kernelsmith},
improve model capabilities through domain-specific supervision,
preference optimization, multi-step reinforcement learning,
or step-level supervision.
Memory-guided agentic search methods, such as
AscendEvolve~\cite{chen2026ascendevolve},
EvoKernel~\cite{zheng2026evokernel}, and
ForgeKernel~\cite{chen2026forgekernel},
leverage platform knowledge and historical experience to guide
kernel generation and optimization.
Despite these advances, existing approaches have limitations
in learning from long-horizon kernel development experience.
Model-centric methods primarily focus on individual optimization
steps or short interaction trajectories, leaving
the rich experience accumulated in long-horizon development
trajectories underexplored.
Memory-guided methods reuse historical experience during search
but rarely internalize such experience into model parameters.
\textit{How to systematically capture, reuse, and internalize
long-horizon kernel development experience remains an open
challenge.}

\begin{figure*}[t]
    \centering
    \includegraphics[width=\textwidth]{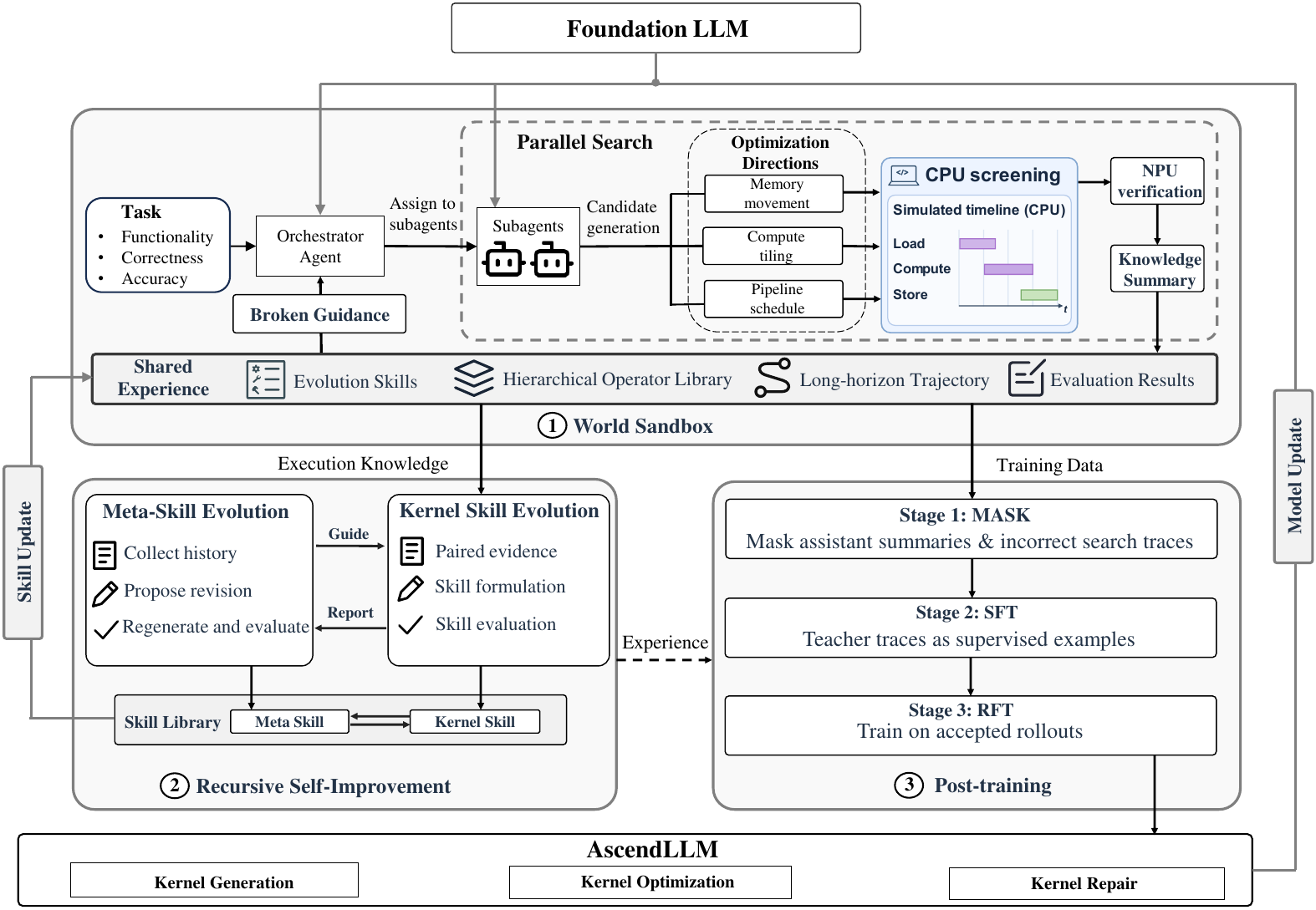}
\caption{Overview of the post-training framework for \ascendllm.
The \textit{world sandbox} collects long-horizon kernel development
trajectories. \textit{Recursive self-improvement} refines kernel skills and
meta-skills using execution evidence. \textit{Agentic post-training} applies
SFT to selectively masked trajectories, then RFT to hardware-verified rollouts.
The updated skills and model guide subsequent development in the sandbox.}

    \label{fig:framework_overview}
\end{figure*}

To address this challenge, we propose an experience-driven
post-training framework for Ascend C kernel generation and optimization, as illustrated in \figref{fig:framework_overview}.
The framework consists of three coupled components that capture, reuse, and
internalize development experience in a closed loop. 
\textit{First}, to capture high-quality kernel development experience,
we build a world sandbox that simulates the kernel
development process. It combines parallel search,
CPU simulation, and Ascend NPU-based evaluation to
generate high-quality kernels and their long-horizon
development trajectories.
\textit{Second}, to reuse development experience across tasks,
we introduce an RSI mechanism.
It refines kernel skills from development trajectories
and evolves meta-skills that govern skill updates.
All updates are validated through controlled evaluation
to ensure their effectiveness across different tasks.
\textit{Third}, to internalize development experience into model parameters, we develop a post-training approach to build
\textbf{\ascendllm},\footnote{\ascendllm is for academic use only, not for commercial use.} a domain-specific LLM for Ascend C
kernel generation and optimization.
Since long-horizon trajectories may contain incorrect
or redundant assistant turns, we use execution feedback
to identify and mask these turns before applying SFT and RFT.

To evaluate the effectiveness of our framework, we conduct experiments on
16 \cannbench~1.1.0 Ascend C operator tasks spanning 320 test cases on
Ascend A3 NPUs. Compared with GLM-5.3, \ascendllm improves the pass
rate from 55.31\% to 100\%, increases the average speedup from $0.55\times$
to $1.30\times$, and raises the composite score from 642.50 to 1218.95.
To verify general-purpose coding transfer, we additionally evaluate
\ascendllm on the C and C++ subsets of Multi-SWE-bench, where it
outperforms GLM-5.3 by raising the issue resolution rate from 55.81\% to
58.91\% on C++ and from 47.66\% to 48.44\% on C.
Ablation studies further confirm that each component of our framework
contributes positively to overall performance.

Our contributions are as follows:
\begin{enumerate}
    \item \textbf{Experience-Driven Post-Training Framework.} We propose
    an experience-driven post-training framework for Ascend C kernel
    development that transfers long-horizon experience from verified
    archives to reusable skills and, ultimately, into \ascendllm.

    \item \textbf{Three Key Technical Innovations.}
    We instantiate this framework through a hardware-verified world
    sandbox for trajectory capture, a
    two-level recursive self-improvement mechanism for controlled skill
    and meta-skill reuse, and an evidence-guided post-training pipeline 
    combining SFT and RFT with selective assistant-turn masking.

    \item \textbf{Empirical Validation on Ascend NPUs.} On \cannbench~1.1.0 over Ascend A3 NPUs, \ascendllm outperforms GLM-5.3, improving the pass rate from 55.31\% to 100\% and the average speedup from $0.55\times$ to $1.30\times$, while transferring positively to Multi-SWE-bench C and C++ tasks, with ablations confirming each component.
\end{enumerate}

\section{Problem Formulation}
\label{sec:formulation}

This section formalizes the tasks, long-horizon trajectories, and
feedback signals shared across the world sandbox, recursive
self-improvement, and post-training.

\subsection{Task Definition}
\label{sec:formulation_task}

Each task $x$ is specified by a fixed contract $\mathcal{C}_x$ shared
across search, trajectory filtering, and training. The contract defines
operator semantics, input shapes, data types, tensor layouts, numerical
tolerances, evaluation protocols, a reference implementation, and a test
suite $\mathcal{T}_x=\{1,\dots,n_x\}$ with baseline latencies
$t^{\mathrm{ref}}_i$ for $i\in\mathcal{T}_x$. Tasks span kernel
generation (implementing a correct Ascend~C kernel according to the specification)
and kernel optimization (reducing latency compared to a baseline).

A candidate kernel $k$ is valid on $x$, written $v(k;x)=1$, only if it
compiles for the target Ascend architecture, passes the full numerical
correctness suite under $\mathcal{C}_x$, and yields valid latency
measurements on the Ascend NPU for every test case in $\mathcal{T}_x$
(otherwise $v(k;x)=0$). Performance is scored by the hardware-measured
return
\begin{equation}
    R(k;x)=
    \begin{cases}
        \displaystyle
        \frac{1}{|\mathcal T_x|}
        \sum_{i\in\mathcal T_x}
        \log\!\left(\frac{t_i^{\mathrm{ref}}}{t_i(k)}\right),
        & v(k;x)=1, \\[6pt]
        -r_{\mathrm{fail}},
        & v(k;x)=0,
    \end{cases}
    \label{eq:search_return}
\end{equation}
where $t_i(k)$ is the measured Ascend NPU latency of $k$ on case $i$ and
$r_{\mathrm{fail}}>0$ is an explicit failure penalty. For valid candidates, $\exp R(k;x)$ equals the geometric-mean speedup
across test cases. The latency-based return requires all validity checks
to pass, including compilation, numerical correctness, and valid latency
measurements for every test case.

\subsection{Long-Horizon Trajectories}
\label{sec:formulation_trajectory}

We model kernel development as multi-turn interaction with the sandbox.
At step $t$, state $s_t$ records the current code, task contract,
accumulated feedback, and edit history; action $a_t$ is an executable
edit, debug, measurement, or fusion step issued by an LLM worker; and
the sandbox returns a structured observation $o_{t+1}$. Each recorded
state is reconstructed as $s_{t+1} = f(s_t, a_t, o_{t+1})$. A research trajectory for task $x$ with horizon $T$ is
\begin{equation}
\tau = \bigl(s_1,a_1,o_2,s_2,\dots,a_T,o_{T+1}\bigr),
\label{eq:trajectory}
\end{equation}
binding each action to the exact code version it modified and preserving
observation provenance (simulated versus hardware-measured, with
per-case coverage) across the agent hierarchy.

The terminal observation $o_{T+1}$ yields the final candidate kernel
$k_{\mathrm{end}}(\tau)$. For RFT, a trajectory is accepted only if
$v(k_{\mathrm{end}}(\tau);x)=1$ and
$R(k_{\mathrm{end}}(\tau);x)\ge\rho_{\mathrm{acc}}$ with
$\rho_{\mathrm{acc}}\ge 0$. Trajectory acceptance depends on verified
hardware outcomes and is separate from message-level supervision.
In a serialized record $C=(m_1,\ldots,m_n)$ of $n$ messages, assistant
turns may be excluded from the loss but retained as context for learning
to diagnose and repair errors using execution feedback.

\subsection{Feedback Signals}
\label{sec:formulation_feedback}

The sandbox exposes two strictly separated feedback channels. CPU
screening runs compiled kernels on a CPU simulator to provide
fast diagnostics (completion status, output checks, simulated per-core
latency, and instruction traces) solely as a pre-filter, never as a
substitute for hardware timing. Ascend NPU evaluation is the sole
official source of correctness and kernel latency under the frozen
protocol of $\mathcal{C}_x$, with an evaluation bridge separating
compiler, execution, environment, and measurement failures so incomplete
or stale runs cannot pass as success. Together, these signals guide
 PUCT (Predictor Upper Confidence bounds applied to Trees)-based search~\cite{silver2018alphazero}, skill updates, and
trajectory filtering for post-training, while the benchmark score is
reported separately as a metric.

\section{World Sandbox}
\label{sec:laboratory}

We build the world sandbox, an executable environment for Ascend
C kernel development. Agents are designed to implement, test, and optimize candidate kernels under fixed task contracts, while the sandbox records their actions, structured execution feedback, and final generated operators. The sandbox also produces
validated kernels and long-horizon trajectories. These trajectories support
the kernel-skill refinement mechanism in Section~\ref{sec:SkillRSI}, and the model
post-training component in Section~\ref{sec:post_training}.

\subsection{Parallel Search and Kernel Fusion}
\label{sec:parallel_search_fusion}

\begin{figure*}[t]
    \centering
    \includegraphics[width=\textwidth]{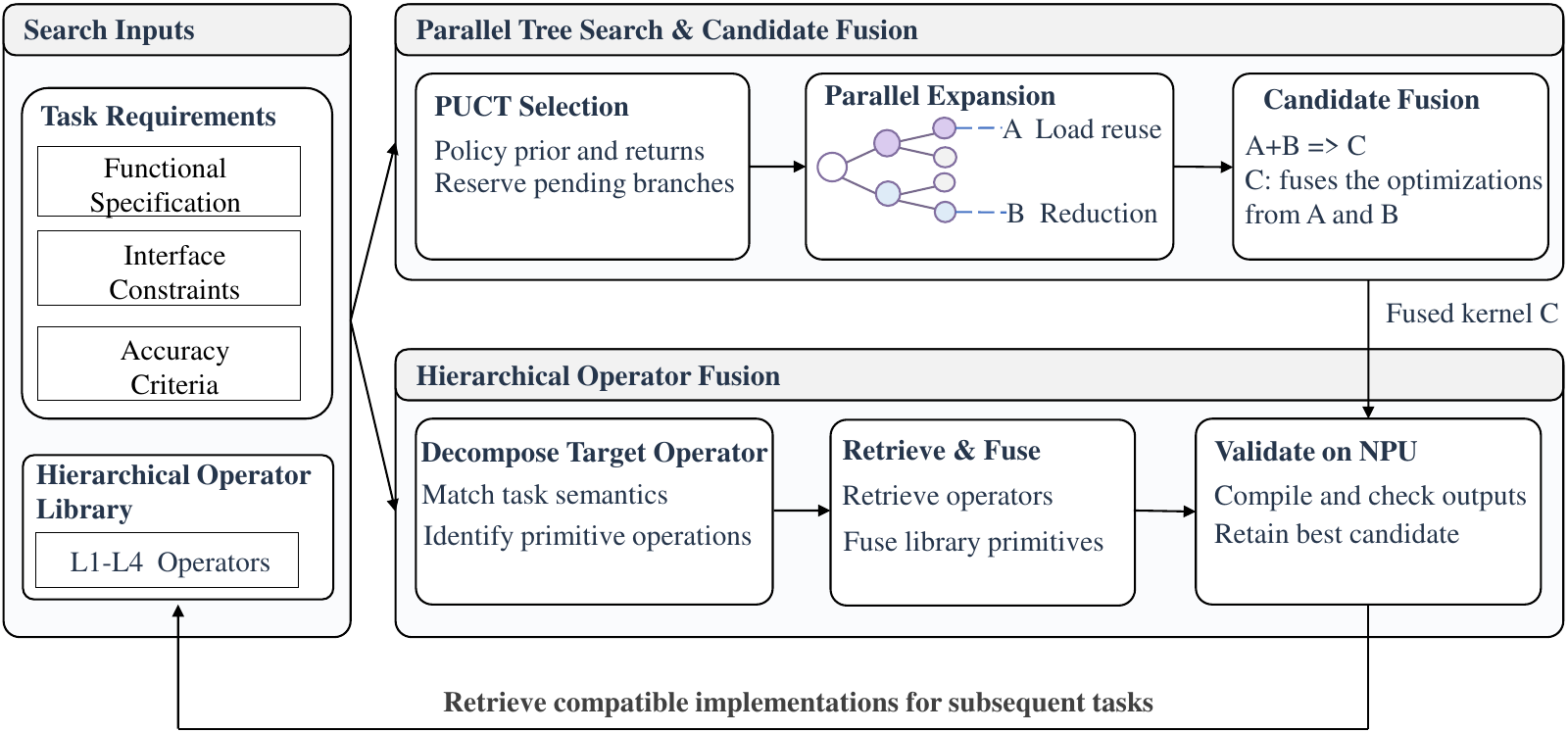}
    \caption{CoEvoSearch explores candidate kernel implementations by parallel tree search, with cross-branch merging and hierarchical operator fusion both leading to Ascend NPU evaluation.}
    \label{fig:coevo_search_fusion}
\end{figure*}

We propose \textbf{CoEvoSearch} to collect high-quality trajectories
for Ascend kernel optimization.
Given an operator task $x$ and reference examples, CoEvoSearch
explores alternative implementations through parallel tree search.
As shown in \figref{fig:coevo_search_fusion}, it constructs new
candidates in two ways. Cross-branch candidate merging combines
compatible edits to the same operator. Hierarchical operator fusion
composes producer and consumer implementations from the L1--L4 operator
library into a single kernel. All candidates are evaluated under the
same task contract $\mathcal C_x$, which fixes the operator semantics,
input shapes, data types, layouts, numerical tolerances, and timing
protocol.

\paragraph{Parallel search.}
A search state $s$ records the current implementation and the feedback
from previous edits. Workers expand complementary branches in separate
workspaces, exploring changes to memory movement, compute tiling, and
pipeline scheduling~\cite{cao2026ksearch,zhu2022roller,zheng2020ansor}.
Because NPU measurements can remain pending while other workers select
their next edits, the Orchestrator Agent augments
PUCT~\cite{silver2018alphazero} with a penalty for outstanding
assignments. It selects an action from the feasible edits
$\mathcal A(s)$ according to
\begin{equation}
    a^\star \in
    \operatorname*{arg\,max}_{a\in\mathcal A(s)}
    \left[
        Q(s,a)
        + c_{\mathrm{puct}}\,p_\theta(a\mid s)
          \frac{\sqrt{1+N(s)}}{1+N(s,a)}
        - \lambda I(s,a)
    \right].
    \label{eq:parallel_search}
\end{equation}
Here, $Q(s,a)$ is the average search return backed up through edge $(s,a)$,
$p_\theta(a\mid s)$ is the policy prior, and $N(s)$ and $N(s,a)$ count
completed visits to the state and edge, respectively. The coefficient
$c_{\mathrm{puct}}$ controls exploration. The reservation count $I(s,a)$
increases when a worker is assigned to the edge and decreases when the
assignment ends. Each outstanding reservation lowers the selection score
by $\lambda$, allowing other branches to receive search effort while
hardware results are pending. 

CoEvoSearch screens candidate kernels on the CPU before evaluating
them on the target Ascend NPU under the validity gate $v(k;x)$ and
hardware-measured return $R(k;x)$ defined in \eqnref{eq:search_return}. Each completed evaluation updates
the values along its selected search path.
Among valid candidates, CoEvoSearch retains the kernel with the
highest return.

\paragraph{Cross-branch merging.}
Different edit histories can expose the same optimization opportunity,
as suggested by work on state abstraction in tree
search~\cite{hostetler2014aggregation,hostetler2017samplebased,fu2023accelerating}.
For example, one branch may eliminate a redundant global-memory load
while another improves the reduction schedule. CoEvoSearch transfers
the loading strategy only when it is compatible with the recipient's
layout, data dependencies, buffer lifetimes, and synchronization
requirements.
Both parents and transferred edits are archived.
Each merged kernel is evaluated on hardware; its return is backed up
once along its designated path.

\paragraph{Hierarchical operator fusion.}
For a composite task, CoEvoSearch retrieves implementations from the
L1--L4 operator library that match the semantics, shapes, data types,
and layouts of the target computation. Let $G=(V,E)$ denote the target
subgraph, where $V$ contains the operators and $E$ specifies their data
dependencies. Given a retrieved implementation $k_u$ for each operator
$u\in V$, the fusion operation $\mathcal F$ constructs a candidate kernel
under the task contract,
\begin{equation}
    k_{\mathrm{fuse}}
    = \mathcal F\!\left(G,\{k_u\}_{u\in V};\mathcal C_x\right).
    \label{eq:hierarchical_operator_fusion}
\end{equation}
CoEvoSearch jointly selects tile boundaries, shared buffers, and an
execution schedule so that a consumer can reuse its producer's output
on chip~\cite{wu2025mirage,shi2023welder}. Eliminating an intermediate
write to global memory can reduce latency, but a larger fusion region
can also increase on-chip storage requirements and synchronization
costs. CoEvoSearch therefore keeps the unfused implementation eligible
and compares each admitted fusion under the same correctness checks
and NPU timing protocol~\cite{ouyang2025kernelbench}.
The library stores validated implementations with source lineage
and evaluation results for reuse.

\subsection{Execution Feedback and Kernel Refinement}
\label{sec:hardware-feedback}

\begin{figure*}[t]
    \centering
    \includegraphics[width=0.85\textwidth]{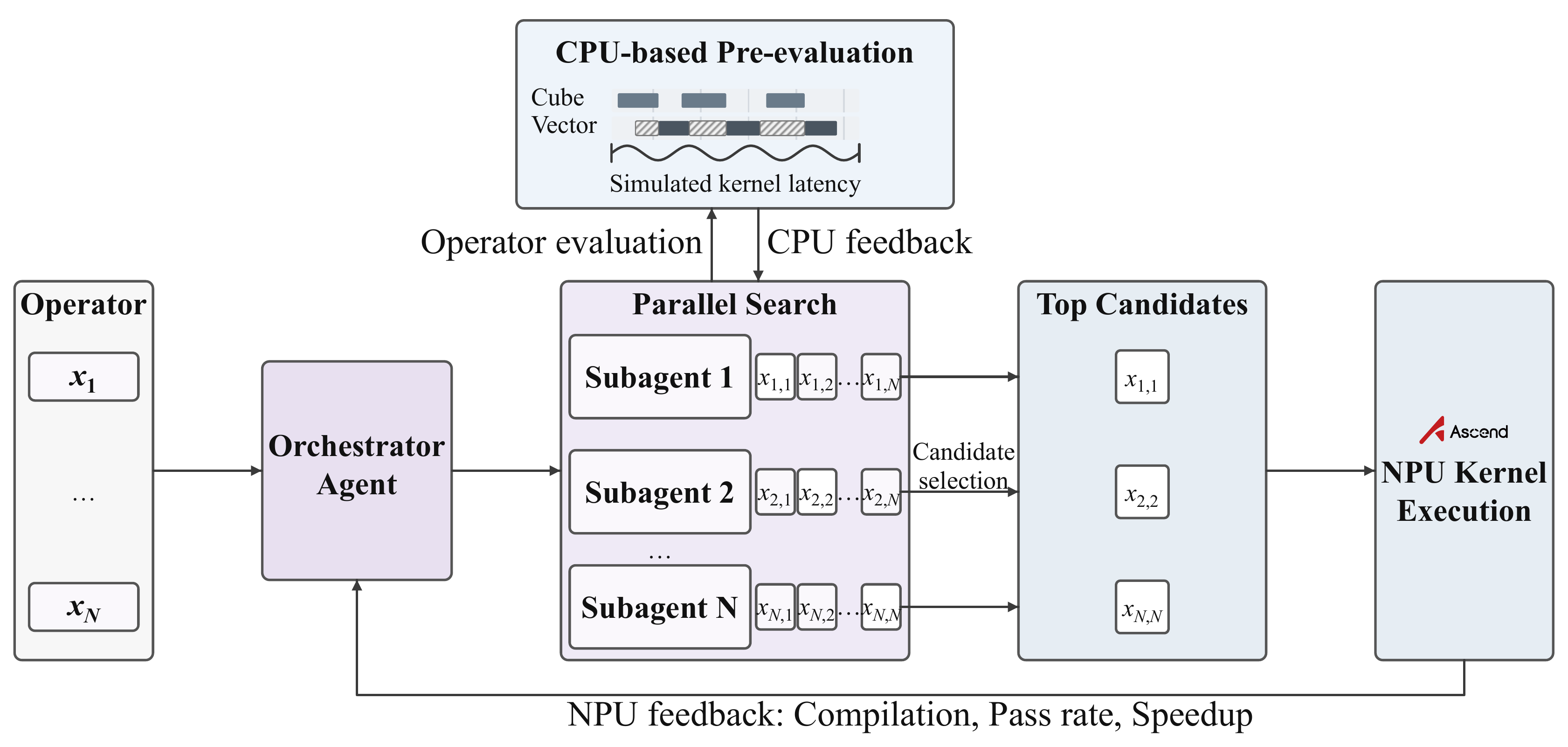}    
    \caption{Operator subagents screen candidates with the CPU latency
simulator before selected candidates receive official Ascend NPU
feedback on compilation, pass rate, and speedup.}
    \label{fig:agent}
\end{figure*}

CoEvoSearch scores candidates with execution feedback and keeps verified
trajectories for training.
The CPU latency simulator and official Ascend NPU measurement supply this
information to Kernel Refinement.
In \figref{fig:agent}, the Orchestrator Agent assigns operators
$x_1,\ldots,x_N$ to Subagent~1 through Subagent~$N$ and schedules the
Ascend NPU.
Subagent~$i$ generates and revises candidates
$x_{i,1},x_{i,2},\ldots,x_{i,N}$ in an isolated workspace, screens them
with our CPU latency simulator, and submits a candidate that has reached
its local target to the Top Candidates, such as $x_{1,1}$, $x_{2,2}$, and $x_{N,N}$
in the figure.
Official NPU evaluation then returns a record that contains compilation,
pass rate, speedup, per-case outcomes, coverage, and source-tagged
measurements.
Results return to the Orchestrator Agent and, when another revision is
required, to that subagent.
PUCT and the value model select the branch, and the subagent applies
optimization skills to predict, implement, and re-evaluate the edit.

\paragraph{CPU simulation feedback.}
Subagents screen and diagnose candidates using an offline backend
built around our CPU latency simulator.
Adapters compile device kernels and launch them with recorded inputs,
launch geometry, tiling, and workspace settings.
The simulator models device instructions and their dependencies on
the CPU, while host elapsed time is recorded separately.
Matched CPU and NPU runs share identical source code, inputs, compiler
flags, and target chip configuration.
Traces provide instruction hotspots, engine activity, and timestamps.
The interval from a direct memory access (DMA) issued by the memory
transfer engine (MTE) to completion includes queuing and overlap.
Subagents diagnose stalls by relating this interval to each buffer's
producer, last reader, and synchronization event.
Ascend NPU profiling provides device traces for candidates promoted
to hardware evaluation.
Across 58 matched kernel--case pairs on Ascend~A3, simulated kernel
times correlate with measured operator latencies
(\tabref{tab:cpu-npu-latency-agreement}).
Simulated timings cover the kernel execution window and are sufficient
for coarse ranking; official scores use only measured Ascend NPU
kernel latency.

\begin{table}[ht]
  \centering
  \caption{Correlation between CPU-simulated and Ascend NPU-measured latencies.}
  \label{tab:cpu-npu-latency-agreement}
  \small
  \setlength{\tabcolsep}{12pt}
  \begin{tabular}{cccc}
    \toprule
    \textbf{Cases} &
    \textbf{Spearman's} $\rho$ $\uparrow$ &
    \textbf{Pearson's} $r$ $\uparrow$ &
    \textbf{MdAPE} $\downarrow$ \\
    \midrule
    58 & 0.74 & 0.84 & 21.9\% \\
    \bottomrule
  \end{tabular}
\end{table}

\paragraph{Ascend NPU feedback.}
The evaluation bridge isolates the reference tests and freezes candidate
source code before verifying full case coverage.
Compilation and execution failures trigger code repairs; environment
failures and invalid measurements trigger setup repairs.
The checker compares candidate and reference outputs on identical
inputs. Each case must execute successfully and meet the contract's
numerical tolerances; operator acceptance requires full case coverage.
Subagents diagnose errors in accumulation precision, operation ordering,
conversions, and rounding, checking tail tiles, buffer reuse, and
special values.
Native kernel durations are aggregated within each round, reduced to
the prescribed per-kernel medians, and summed across kernels under
the protocol's warm-up, cache handling, repetition, and timing
boundaries.
Per-case speedup is $t_i^{\mathrm{ref}}/t_i(k)$ for a candidate kernel
$k$ on test case $i$, using the baseline and candidate NPU kernel
durations in \eqnref{eq:search_return}.
Official scores use only native NPU kernel durations, logged separately
from simulated and wall-clock times.

\paragraph{Kernel refinement.}
Refinement proceeds from coarse to fine.
Shapes, layouts, and core workloads first determine the algorithm,
fusion boundaries, Cube/Vector mapping, and work partitioning.
Later edits tighten tiling, on-chip buffering, and event dependencies,
then tune individual transfers and instructions.
For each on-chip buffer, a pipeline edit names the producer and the last
reader, and fixes the reuse condition, event, capacity, and alignment
so the transfer stays legal.
Unexpected latency changes prompt inspection of the affected cases and,
when needed, the simulation trace or NPU profile.
MTE traffic, bandwidth, and event order distinguish excessive movement,
undersized requests, and stalled consumers, and they guide the next
local edit.
Persistent regressions or a higher total cost send the subagent back to
the algorithm or the work partition.
Once the local target is met, the subagent requests official NPU
evaluation.

\FloatBarrier

\subsection{Task Synthesis}
\label{sec:query_synthesis}
To broaden the coverage of operator optimization tasks, we introduce a contract-guided synthesis method that binds computational requirements to hardware API constraints. Each task specifies an executable optimization instance through its mathematical semantics, input and output specifications, implementation constraints, and correctness criteria. All synthesized tasks conform to \cannbench interface conventions, allowing them to reuse the same task-loading and evaluation procedure.

\paragraph{Semantic and workload expansion.}
We expand tasks across operator semantics and workload configurations.
Semantic expansion covers operator families and compatible compositions,
including elementwise operations, type conversions, reductions,
normalization, sorting, matrix operations, and fused kernels.
Each task has an explicit computational contract.
Workload expansion varies shapes, data types, attributes, and layouts
within that contract to target failures involving unaligned or singleton
dimensions, tail blocks, rounding boundaries, and different reduction
extents and axes.

\paragraph{Consistency and executable validation.} A synthesized task is accepted only if its specification, test inputs, and reference computation are jointly consistent. Validation checks interface compatibility, shape and data-type constraints, and API constraints. It also verifies that the independently implemented reference path is consistent with the specified semantics. Correctness criteria, including numerical tolerances, are established before evaluating candidate kernels. We prioritize deterministic, executable checks and supplement them with semantic review when necessary. Passing validation confirms only that a task is well-defined and ready for evaluation; candidate kernels still undergo separate correctness and performance benchmarking on the target hardware.

\paragraph{Feedback-driven refinement.}
Task synthesis cycles through generation, validation, and repair.
Feedback identifies violated constraints and guides repairs; contract
changes trigger revalidation of dependent specifications, tests, and
reference implementations. Tasks still inconsistent at the repair
limit are discarded. Accepted tasks enter the World Sandbox for
trajectory collection; contracts, generation lineage, validation
outcomes, and audit logs are retained for diagnosis and skill refinement.

\subsection{Trustworthy Operator Evaluation}
\label{sec:eval-integrity}

The evaluation system separates operator generation from verification. An outer harness guides the agent in implementing an Ascend~C operator in an isolated workspace. An independent evaluation environment compiles the submission, compares its numerical outputs against a reference implementation, and measures kernel execution time on an Ascend NPU.

Profiling records are used to verify execution of the submitted kernel, and held-out cases assess whether the implementation handles valid inputs beyond the disclosed test set. Official scores follow the benchmark protocol. A trajectory is admitted to the training corpus as a successful example only if it passes all applicable checks and the supporting evidence is complete.

\subsubsection{Preventing Evaluation Hacking}
\label{sec:eval-anticheat}

The protocol checks test integrity, numerical correctness, kernel
execution, and input coverage. \tabref{tab:false-pass-summary}
summarizes safeguards against invalid submissions passing evaluation.

\begin{table}[!ht]
  \centering
  \caption{Potential evaluation violations, safeguards, and training-corpus admission criteria.}
  \label{tab:false-pass-summary}
  \footnotesize
  \setlength{\tabcolsep}{4pt}
  \renewcommand{\arraystretch}{1.15}
  \begin{tabular}{p{0.16\linewidth} p{0.35\linewidth} p{0.43\linewidth}}
    \toprule
    \textbf{Category} & \textbf{Potential violation} & \textbf{Safeguards and admission criteria} \\
    \midrule
    Test bypass
      & Altering test cases, numerical tolerances, or verification logic, or skipping failing cases
      & Isolate official tests, verify critical files, and audit case execution. Exclude trajectories with evidence of tampering or incomplete execution of required tests. \\
    CPU fallback and failure to execute the submitted kernel
      & Performing the target computation on the CPU and returning the result to the NPU, or returning a result without invoking the submitted kernel
      & Monitor device-to-host transfers and verify kernel execution through independent profiling. Exclude trajectories with detected violations or insufficient execution evidence. \\
    Shape or case hard-coding
      & Specializing to disclosed shapes, attributes, or cases such that other valid inputs are unsupported
      & Evaluate held-out shapes, attribute combinations, and boundary inputs, including dynamic inputs where required. Exclude trajectories that fail these checks. \\
    \bottomrule
  \end{tabular}
\end{table}

A protected process runs the official tests. Each task uses a
restricted sandbox with access to public task materials, isolated from the code, logs, and caches of other tasks and prior runs.
Retries rebuild the sandbox from a common initial environment;
tasks are terminated if isolation fails. To ensure evaluation integrity, official tests are executed by a
protected process, and official leaderboard evaluations additionally
include hidden test cases to assess correctness on undisclosed inputs.

The wrapper prepares tiling and dispatch parameters, allocates output
tensors, and launches the submitted kernel, which must perform the
target computation on the Ascend NPU. Wrapper operations overlapping
that computation are manually reviewed against submission rules.
Trajectories with failed profiling or insufficient execution evidence
are excluded from the successful training set.

During performance measurement, the evaluator varies input addresses
to reduce reuse of outputs cached by address. It verifies that
output tensors are contiguous before numerical comparison.

\subsubsection{Environment and Resource Management}
\label{sec:eval-resources}

\begin{figure}[!htbp]
  \centering
  \includegraphics[
    width=\linewidth,
    height=0.4\textheight,
    keepaspectratio
  ]{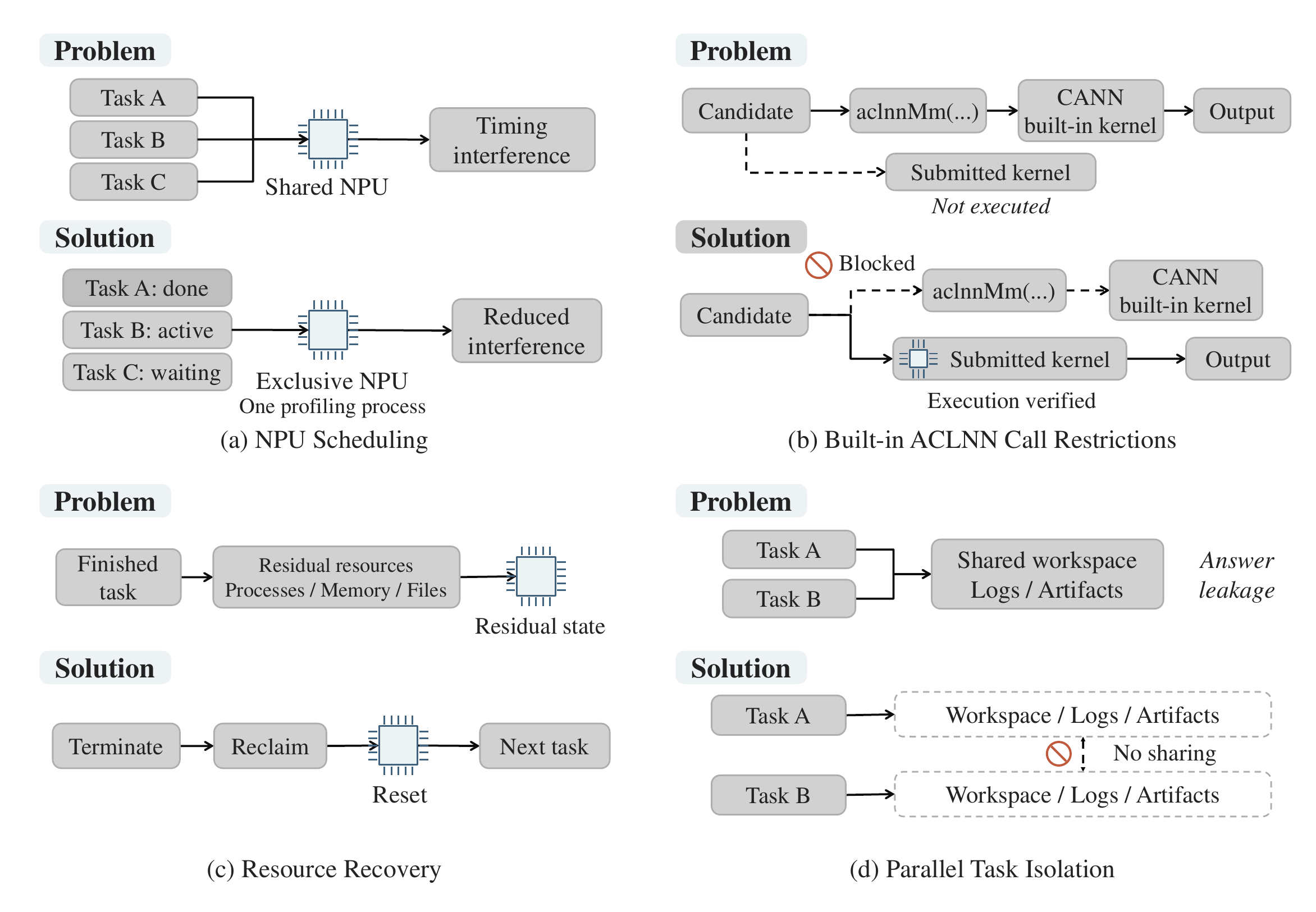}
  \caption{Overview of environment and resource management controls: (a) exclusive NPU scheduling;
  (b) ACLNN restrictions and kernel execution checks;
  (c) resource recovery; (d) parallel-task isolation.}
  \label{fig:env-isolation}
\end{figure}

Device contention, residual state, and cross-task information leakage can affect concurrent evaluation. \figref{fig:env-isolation} summarizes four controls for the evaluation environment.

\paragraph{Device scheduling.}
The scheduler assigns healthy, idle NPUs to evaluation workers and
preserves the device mapping across parent and child processes so that
both use the assigned NPU. During profiling, each NPU runs at most one
evaluation process, preventing concurrent evaluations from competing
for device resources during timing measurements.

\paragraph{Environment isolation and restrictions on built-in ACLNN calls.}
Code generation and scoring run in separate environments. The precompiled kernel directory for built-in CANN operators is moved in its entirety to a backup location. Built-in ACLNN operators that depend on this directory can no longer dispatch their kernels, preventing candidates from delegating the target computation to these operators. Evaluation warmup uses custom kernels. A global lock serializes evaluation steps that update shared software, preventing one task from loading another task's implementation.

\paragraph{Resource recovery.}
Verification is limited to $1800$~s per operator. On timeout, the
outer harness logs the event and terminates the process group.
Retries stop after two failures per case and may use another healthy
device if needed. Under memory pressure, evaluation child processes
are terminated first. Repeated failures within a short interval
trigger cache release and, if necessary, a device reset after
profiling ends. If recovery fails, remaining cases on that device
are skipped.

\paragraph{Parallel-task isolation.}
Each task runs in a dedicated sandbox with its own agent-service
process and session store. Logs and artifacts are stored separately
for each task, keeping execution records and generated files isolated
across concurrent runs. Exclusive device allocation also limits the
number of evaluation child processes that can run concurrently.

\paragraph{Accuracy verification, performance measurement, and scoring.}
We use \cannbench 1.1.0 to evaluate the operators. By default, the benchmark uses a relative-error checker based on Mean Relative Error(MERE) and  Max Relative Error(MARE), with thresholds specified by data type, and computes reference outputs on the CPU in FP64. Performance measurement enables NPU frequency boosting and L2 cache clearing by default. The default protocol runs three candidate warmup iterations and collects five timing samples, reporting the median of the valid measurements. When parsing profiling records, the evaluator first identifies and excludes frequency-boosting and cache-clearing kernels by their designated names. It also matches operator types and input shapes for compatibility with legacy records.

Let $T_{\mathrm{baseline},i}$, $T_{\mathrm{HW},i}$, and $T_{\mathrm{cand},i}$ denote the baseline execution time, the hardware-derived lower bound, and the candidate execution time for case $i$, respectively. With valid baseline and candidate timings, $T_{\mathrm{baseline},i}>T_{\mathrm{HW},i}$, and a positive denominator, the per-case performance score is
\begin{equation}
\label{eq:sol-score}
  \mathrm{Score}_i
  =
  \frac{T_{\mathrm{baseline},i}-T_{\mathrm{HW},i}}
       {(T_{\mathrm{cand},i}-T_{\mathrm{HW},i})
        +(T_{\mathrm{baseline},i}-T_{\mathrm{HW},i})}.
\end{equation}
Matching the baseline yields a performance score of $1/2$, and reaching the hardware lower bound yields $1$. If the candidate execution time falls below that bound and the denominator remains positive, the score can exceed $1$ and is retained without clipping. Under the same measurement protocol, the notation used for the search process gives $T_{\mathrm{baseline},i}=t_i^{\mathrm{ref}}$ and $T_{\mathrm{cand},i}=t_i(k)$.

If compilation succeeds and no anti-cheating rule forces a zero
score, evaluation weights compilation and execution, accuracy, and
performance by $0.2$, $0.3$, and $0.5$, respectively.
With $N$ scored cases, $n_{\mathrm{run}}$ receiving compilation and
execution credit, and $A$ passing accuracy checks, the score is
\begin{equation}
\label{eq:op-score}
  S
  =
  \frac{20\,n_{\mathrm{run}} + 30A + 50\sum_i q_i}{N},
\end{equation}
where $q_i=\mathrm{Score}_i$ and the sum covers only cases that pass
accuracy checks and have computable performance scores.
Compilation failure sets the operator score to zero.
After compilation succeeds, cases classified as compilation or
execution failures, including runtime exceptions and incompatible
output structures, lose compilation and execution credit.
Profiling collection failure removes the affected case's performance
credit. If a case passes accuracy checks and profiling collection
succeeds but yields no valid NPU kernel execution record, the entire
operator receives a zero score.

With full compilation, execution, and accuracy credit, and no
anti-cheating rule forcing a zero score, the operator scores $50$
when profiling collection fails on all cases, $75$ when all cases
match baseline latency, and $100$ when all cases reach their
hardware-derived lower bounds.

The official benchmark total sums operator scores. A level total under the
same rule is the sum of that level's operator scores;
Section~\ref{sec:exp_main} reports per-level averages and uses this sum only
for the overall score.
Cross-machine comparisons require matching evaluation frameworks,
task suites, NPU hardware, CANN and driver configurations, and
evaluation images where applicable. These standardized records
support the skill updates described next.
\section{Recursive Self-Improvement Mechanism}
\label{sec:SkillRSI}

\begin{figure}[!htbp]
    \centering
    \includegraphics[width=\linewidth]{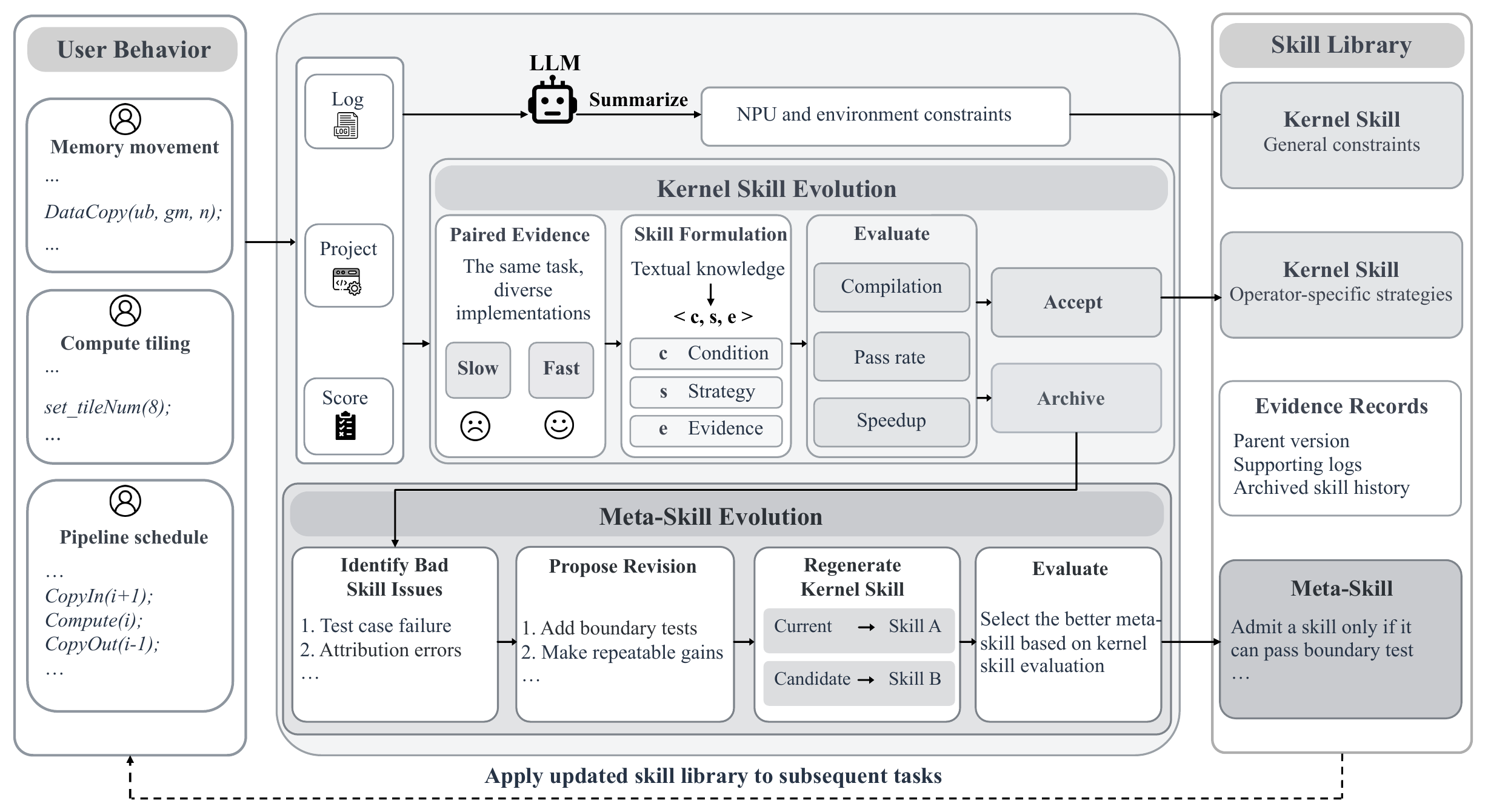}
    \caption{The mechanism of Skill RSI. Users contribute kernel-development trajectories and execution feedback. Kernel skills capture general constraints and operator-specific strategies derived from paired evidence, while meta-skills analyze failed skill histories to guide better kernel skill generation.}
    \label{fig:skillrsi-overview}
\end{figure}

Skill RSI mines historical trajectories and leverages empirical evidence to co-evolve both kernel skills and meta-skills (\figref{fig:skillrsi-overview}). Specifically, kernel skills guide operator implementation, error repair, and performance optimization,
whereas meta-skills govern how kernel skill failures are diagnosed and revised from historical evidence.
In each RSI round, validated execution feedback updates the active kernel skill library. Simultaneously, archived revision outcomes and failure patterns refine the meta-skill for subsequent rounds. Across all optimization stages, both levels enforce identical task contracts, correctness tolerances, and benchmarking protocols to ensure rigorous evaluation.

\subsection{Kernel Skill Evolution}

The kernel skill library stores hardware constraints verified for target Ascend devices alongside optimization strategies for individual operators. These constraints govern data types, memory alignment, data movement, on-chip buffering, synchronization, and kernel launches. Formally, each kernel skill is structured as a triple:
\begin{equation}
    \sigma = (c, s, e),
    \label{eq:skillrsi-contract}
\end{equation}
where $c$ specifies the applicability conditions, $s$ prescribes the execution strategy, and $e$ records supporting empirical evidence and counterexamples. As illustrated in \tabref{tab:fp16-summation-skill}, an FP16 summation skill applies to long reductions ($c$), requires FP32 intermediate accumulation ($s$), and supports this strategy through paired numerical error measurements against native FP16 accumulation ($e$). Both skill versions and their evidence are preserved across rounds, while candidate and archived entries remain isolated from the active library.

\begin{table}[!t]
    \centering
    \footnotesize
    \caption{Illustrative kernel skill example for FP16 summation.}
    \label{tab:fp16-summation-skill}
    \begin{tabular}{p{0.1\linewidth} p{0.8\linewidth}}
        \toprule
        \textbf{Field} & \textbf{Description} \\
        \midrule
        Condition & Reduction or summation operators on FP16 tensors where the reduction length exceeds a threshold or poses accumulation error and overflow risks. \\
        \addlinespace
        Strategy & Accumulate intermediate sums in FP32, cast back to FP16 at output, and tile the reduction axis within buffer capacity with pipeline synchronization. \\
        \addlinespace
        Evidence & Paired numerical error comparisons between FP16 and FP32 accumulation on identical inputs from restored execution evidence. \\
        \bottomrule
    \end{tabular}
\end{table}

As shown in \figref{fig:skillrsi-overview}, kernel skill evolution proceeds through three stages: paired evidence collection, skill formulation, and skill evaluation. In the first stage, we pair execution logs, projects, and evaluation scores from the same kernel task across diverse implementations. Comparing a failed implementation with its repaired version yields evidence of correctness recovery, whereas comparing two correct implementations yields evidence of performance differences.

Building on this paired evidence, the skill formulation stage distills textual knowledge into structured $(c, s, e)$ skill entries. Next, the evaluation stage assesses candidate skills across three criteria: compilation, pass rate, and speedup. Acceptance criteria are fixed before testing: repair skills must improve pass rate, whereas optimization skills must achieve speedups beyond measurement noise. Skills that pass these checks are added to the active kernel skill library as operator-specific strategies, while candidates that fail or are replaced are moved to the archive. Archived entries and their counterexamples remain preserved in the evidence records for meta-skill evolution.

\subsection{Meta-Skill Evolution}

Kernel skills capture operator-specific strategies, and meta-skills govern how kernel skills are filtered and maintained across tasks. As illustrated in \figref{fig:skillrsi-overview}, the system inspects archived kernel skills, execution logs, and historical outcomes to identify skill failure patterns such as test case failures and performance degradation. 
By analyzing historical skill proposals, evidence, and archived entries, the system identifies systematic bottlenecks in the update pipeline. Recurring failure patterns directly motivate meta-skill revisions. For example, frequent out-of-memory errors near resource limits trigger stricter boundary-testing rules.
It can propose revisions to the skill-generation and admission rules, such as checking for counterexamples, requiring repeatable performance gains, or enforcing boundary tests prior to skill acceptance.

To ensure that revisions to the update procedure genuinely improve downstream synthesis, candidate meta-skills undergo rigorous controlled ablation. 
The current meta-skill and the candidate meta-skill are applied to produce comparative skill outputs under equal task contexts and budgets. The evaluation stage selects the superior meta-skill based on downstream kernel skill evaluation across compilation success, pass rate, and execution latency. Accepted meta-skills update the component in the skill library and guide kernel skill evolution in subsequent RSI rounds, while supporting logs and histories remain preserved in the evidence records.

\subsection{Inner and Cross-Task Evolution}
\label{sec:broken_guidance}

\paragraph{Inner evolution.}
Inner evolution refines kernel candidates within the current operator
task. Execution feedback guides successive edits, and each validated
candidate is compared with the incumbent under the same task contract.
A search branch can nevertheless consume substantial tokens refining a
tiling or scheduling strategy while leaving the dominant bottleneck
unresolved. To detect this pattern, the Orchestrator Agent tracks token
expenditure and score improvement separately for each branch.

For branch $b$, let $C_{b,t}$ denote its cumulative token consumption
through step $t$, and let $S^*_{b,t}$ denote the highest official
operator score attained by a validated kernel on that branch through
step $t$, as defined in \eqnref{eq:op-score}. Over a window of $w$
steps with a validated score available at both endpoints, we compute
\begin{equation}
    \Delta C_{b,t}=C_{b,t}-C_{b,t-w},
    \qquad
    \Delta S_{b,t}=S^*_{b,t}-S^*_{b,t-w}.
\end{equation}
The branch is flagged as stalled when
\begin{equation}
    \operatorname{Stall}(b,t)=
    \mathbb{I}\!\left[
        \Delta C_{b,t}\geq B_{\mathrm{stall}}
        \;\land\;
        \Delta S_{b,t}\leq\epsilon
    \right],
    \label{eq:broken_guidance_trigger}
\end{equation}
where $\mathbb{I}[\cdot]$ is the indicator function that equals one when
its condition holds and zero otherwise, $B_{\mathrm{stall}}$ is a token threshold and $\epsilon$ is
measured in official score points. The criterion captures low-yield
refinement even when successive edits differ.

\paragraph{Cross-task evolution.}
We implement cross-task evolution through Broken Guidance. When inner
evolution stalls in a search region $B$, the Orchestrator Agent uses
execution evidence from prior tasks to reconsider where to expand the
current tree. Kernel skills supply reusable transformations and their
applicability conditions, while meta-skills guide the choice of
direction given the observed bottleneck. For example, when tile-size
refinements yield little score gain and execution feedback indicates
redundant data movement, a buffer-reuse strategy validated on a prior
task with a similar access pattern can motivate expansion outside $B$.

\begin{figure}[t]
    \centering
    \includegraphics[width=\linewidth]{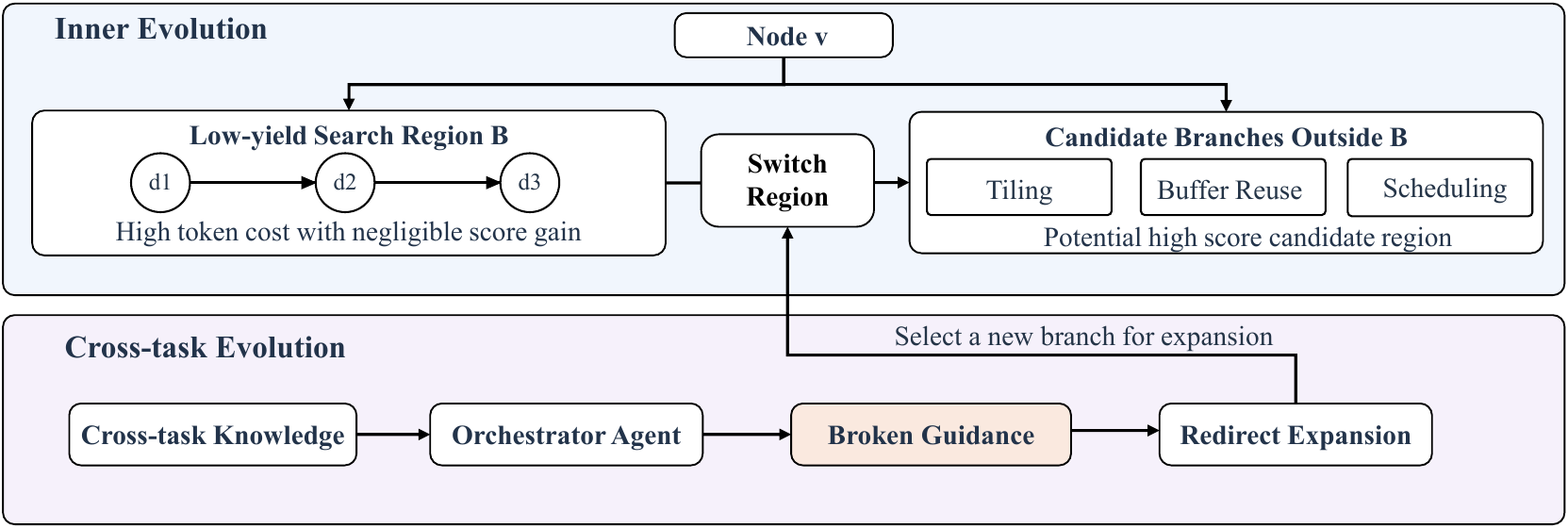}
    \caption{Inner and cross-task evolution in parallel tree search.
    Cross-task evolution uses evidence from prior tasks to redirect inner
    evolution from a low-yield region $B$ to an alternative branch.
    The outcome of the redirected search informs subsequent skill updates.}
    \label{fig:broken_guidance_tree}
\end{figure}

Let $s_t$, $\mathcal{H}_t$, and $\mathcal{F}_t$ denote the current
search state, optimization history, and execution feedback,
respectively. Given retrieved cross-task knowledge $\mathcal{K}_t$,
Broken Guidance generates an instruction $g_t$ that conditions the
next proposed optimization action:
\begin{equation}
    g_t=\mathcal{G}\!\left(
        s_t,\mathcal{H}_t,\mathcal{F}_t,\mathcal{K}_t
    \right),
    \qquad
    a_t^{\mathrm{new}}\sim
    \pi_\theta\!\left(
        \cdot\mid s_t,\mathcal{H}_t,\mathcal{F}_t,g_t
    \right).
\end{equation}
As shown in \figref{fig:broken_guidance_tree}, inner evolution
continues in the alternative region and evaluates the resulting
candidates under the original task contract. The search retains the
incumbent until a new candidate passes validation and meets the
prescribed official score-improvement criterion. The system records
the retrieved strategy, the chosen branch, and its measured outcome.
Successful transfers inform revisions to kernel skills and the
meta-skills that guide future interventions. Unsuccessful transfers
provide counterexamples that help narrow their applicability.

\section{Agentic Post-Training}
\label{sec:post_training}

The world sandbox generates long-horizon trajectories, including both successful and unsuccessful attempts. However, not all trajectories are suitable for model training. To address this issue,
we develop a posterior-evidence-guided agentic post-training approach. Specifically, session-level localization identifies relevant records, while structural
normalization and Retrospective-Span Masking (RSM) handle framework-induced content. Posterior-Evidence Constrained Two-Stage Masking (PEC-TSM) further leverages subsequent evidence to identify valuable assistant messages and mask others.
These processed trajectories are used to train the model through SFT and hardware-verified RFT.

\subsection{Trajectory Identification}
\label{subsec:corpus_indexing}

Human--AI interactions in Ascend development environments span operator implementation, code comprehension, environment configuration, and troubleshooting. To identify operator-generation trajectories across these heterogeneous tasks, we collect interaction events through a unified model access gateway, archive the raw records asynchronously, and construct a session-level index at ingestion. Screening the index before retrieving raw trajectories reduces the need to repeatedly scan and parse complete interaction records.

Each index entry includes the session and parent-session identifiers, the first $N$ user prompts in chronological order, the model name, the Skills list, and the sequence of recorded tool invocations with their available parameters. Session identifiers locate raw trajectories, while parent-session identifiers establish relationships between primary sessions and subsessions. Tool invocations indicate which operations were requested, and execution feedback, when available, indicates their outcomes. Because different tasks can share domain terminology, we use three sequential stages to identify operator-generation sessions.

\paragraph{P0: Domain relevance screening.}
For each session $s$, we search the prompt prefix and relevant tool parameters for domain keywords, compare file paths against CANN-related rules, and check the Skills list against a domain-specific allowlist. If the session contains fewer than $N$ user prompts, we use all available user prompts. We set $F_0(s)=1$ if at least one criterion is satisfied and no exclusion rule applies. Exclusion rules cover platform self-checks, environment diagnostics, proxy-log inspection, and search-only activities. Otherwise, $F_0(s)=0$.

\paragraph{P1: Code-writing behavior screening.}
For sessions that pass P0, we set $F_1(s)=1$ if a file creation, write, or edit invocation targets a file with a recognized source-code extension, or if a Bash invocation matches a configured code-writing pattern. Otherwise, $F_1(s)=0$. Changes to tests and examples may also satisfy these criteria, motivating a separate assessment of task intent.

\paragraph{P2: Task intent classification.}
For sessions that pass both screens, we assemble the prompt prefix, tool invocations, file paths, commands, Skills, and available parent--child relationships into structured evidence $X_s$. An LLM-based classifier $g_\theta$ assigns $F_2(s)=1$ when the task involves generating or modifying core operator code. The positive class includes new implementations, functional extensions, defect fixes, numerical corrections, and performance optimizations. Code comprehension, API queries, documentation, environment setup, and test-only changes receive $F_2(s)=0$. The final session-level indicator is
\begin{equation}
I_{\mathrm{op}}(s)=
\begin{cases}
F_2(s),& F_0(s)=1\land F_1(s)=1,\\
0,&\text{otherwise}.
\end{cases}
\label{eq:operator_task_identification}
\end{equation}

Within retrieval scope $\mathcal{D}$, sessions with $I_{\mathrm{op}}(s)=1$ form the candidate set $\mathcal{D}_{\mathrm{op}}$. We record the classifications in the index field \texttt{task\_intent}. Each subsession retains its individual label, and the primary-session record consolidates the labels of the primary session and its associated subsessions.

Let $\mathcal{H}(r)$ denote the tree comprising primary session $r$ and its associated subsessions. We select the full tree for retrieval if at least one session in the tree is classified as a candidate:
\begin{equation}
J(r)=\mathbb{I}\!\left[\exists s\in\mathcal{H}(r):I_{\mathrm{op}}(s)=1\right].
\label{eq:tree_selection}
\end{equation}
Retrieving the full tree preserves task requirements, implementation decisions, and testing feedback distributed across sessions. A task may still be missed if evidence of task intent and code-writing behavior is split across sessions and no individual session passes both screening stages. After retrieval, we examine the trajectory records for evidence of successful compilation and numerical correctness, screen for anomalous behavior, and identify and protect sensitive information.

\subsection{Selective Masking of Agentic Trajectories}

In SFT, agentic trajectories may contain redundant
summaries introduced by context compaction, errors revealed by later
feedback, and steps with little independent training value. These cases
motivate two complementary methods: RSM identifies retrospective content from compaction boundaries, whereas PEC-TSM evaluates assistant steps using subsequent evidence. Both methods operate at the message level: masked assistant messages remain in the conditioning
context, but all of their tokens are excluded from the training loss.

Let $C=(m_1,\ldots,m_n)$ denote a trajectory and $y_t$ its serialized token
at position~$t$. A token weight $w_t$ equals one only for assistant tokens
retained by all active masking methods and zero otherwise. The common
training objective for the model $\pi_\theta$ is
\begin{equation}
\label{eq:masked-sft}
\mathcal{L}=-\sum_t w_t\log\pi_\theta(y_t\mid y_{<t}).
\end{equation}
The methods can be applied independently or sequentially. In joint use,
RSM first validates and normalizes the trajectory; only trajectories it
retains proceed to PEC-TSM, which evaluates assistant messages not already
masked by RSM. This order preserves the RSM decisions while allowing
additional masks based on posterior evidence.

\subsubsection{Retrospective-Span Masking}
In the compaction template considered here, the framework inserts a
meta-query and a continuation instruction under the user role.
The intervening assistant summary restates information from earlier
turns. Although useful for subsequent execution, this retrospective
content repeats material already represented in the trajectory. RSM
therefore identifies the corresponding interval for loss masking, using
the framework's message structure to distinguish it from ordinary task
execution.

RSM identifies retrospective spans using two template anchors. It first
selects user messages containing \texttt{``what did we do so far''} after
case normalization. For each trigger, it searches subsequent user messages
for \texttt{``continue if you have next steps''}. The earliest matching
message that is not the compaction placeholder~$p$ defines the recovery
point. All assistant messages strictly between these boundaries are
masked. When a trajectory contains multiple triggers, the same rule is
applied to each, and an assistant message is masked if it falls within
any identified span. Assistant messages outside these spans retain their
existing supervision status.

Boundary validation precedes normalization. Because the placeholder also
contains the continuation anchor, treating every anchor match as a
recovery point would close the span prematurely. RSM therefore excludes
exact matches to~$p$ when locating the recovery boundary. If any trigger
has no valid recovery point, the entire trajectory is discarded. This
rule avoids assigning supervision to a partially identified retrospective
span whose endpoint cannot be established from the recorded messages.

After validating the spans, RSM performs a limited structural cleanup.
A placeholder is deleted only if its text exactly matches~$p$ and it
immediately follows the assistant reply to a trigger. For the template
considered here, this placeholder contains no task state; deleting it
therefore removes only the template artifact from the conditioning
context. The summary is retained to preserve continuity with subsequent
execution. Masks remain associated with the same assistant messages after
deletion. \tabref{tab:rsm-example} illustrates the distinction between
masking the summary, deleting the placeholder, and retaining the resumed
task response.

\begin{table*}[!t]
    \centering
    \caption{RSM example with trigger position $i$ and recovery position $k$.}
    \label{tab:rsm-example}
    \small
    \setlength{\tabcolsep}{12pt}
    \begin{tabular}{llll}
        \toprule
        \textbf{Index} & \textbf{Role} & \textbf{Content} & \textbf{RSM action} \\
        \midrule
        $i-1$ & User & Task instruction & Retain \\
        $i$ & User & Meta-query & Retain \\
        $i+1$ & Assistant & Retrospective summary & Mask \\
        $i+2$ & User & Placeholder $p$ & Delete \\
        $k$ & User & Continuation instruction & Retain \\
        $k+1$ & Assistant & Task response & Retain \\
        \bottomrule
    \end{tabular}
\end{table*}
For $T$ triggers, the direct scanning implementation takes
$O(n(1+T))$ time and $O(n)$ space in message units; its time cost is linear
in trajectory length when the number of triggers is bounded. Masked
assistant messages, deleted placeholders, and discarded trajectories are
counted separately to document the effects of processing. RSM depends on
the recorded compaction template, so changes to that template require
corresponding updates to the anchors or the placeholder rule.

\subsubsection{Posterior-Evidence Constrained Two-Stage Masking}
\label{sec:pectsm}

RSM uses structural boundaries to identify retrospective content;
PEC-TSM instead assesses assistant steps during ordinary task execution.
For each eligible message~$m_i$, a large language model judge receives the
complete input trajectory and the target position~$i$. Earlier messages
provide task context, whereas evidence supporting a judgment must come
from messages after~$m_i$ and relate directly to it. In standalone use,
all assistant messages are eligible. In joint use, positions refer to the
trajectory after RSM normalization, and RSM-masked messages remain visible
to the judge but are excluded from further evaluation. Subsequent
evidence is used for offline supervision selection, not as additional
conditioning information for predicting earlier tokens in SFT.

The first stage assigns $J_1\in\{\textsc{Mask},\textsc{Keep}\}$ to identify
errors directly refuted by later feedback. Each error judgment records the
target decision or code fragment, an evidence excerpt, and the basis for
attribution. An overall task failure alone does not justify masking a
particular step. Insufficient evidence or uncertain attribution yields
\textsc{Keep}, meaning that no attributable error has been established;
it does not certify the step's correctness or training value.

In full mode, messages assigned \textsc{Keep} undergo a second judgment,
$J_2\in\{\textsc{Key},\textsc{NotKey}\}$, under the same posterior-evidence
restriction. This stage assesses their distinct contribution to task
execution using explicit categories. Constraint extraction, design,
root-cause analysis, code repair, and strategic tool use are treated as
\textsc{Key}. Routine tool calls, acknowledgments, and repetitions are
marked \textsc{NotKey} only when they lack clear standalone training
value. A tool call is therefore not excluded solely because it invokes a
tool. Uncertain value judgments default to \textsc{Key}.

The following defaults prevent unsupported error-based masking. A
first-stage \textsc{Mask} judgment
with an empty evidence list is downgraded to \textsc{Keep}, after which
the second stage remains applicable in full mode. A failed or unparsable
first-stage response is logged as \textsc{Unknown}; the target is retained
without a second-stage judgment. A failed second-stage call defaults to
\textsc{Key}. Thus, insufficient error evidence may still permit a
separate value judgment, whereas a first-stage execution or parsing
failure bypasses further evaluation of that message.

After applying these defaults, the PEC-TSM mask is
\begin{equation}
\label{eq:final}
\mu_{\mathrm{PEC}}(m_i)=
\begin{cases}
1, & J_1=\textsc{Mask},\\
1, & J_1=\textsc{Keep},\ J_2=\textsc{NotKey},\\
0, & \text{otherwise}.
\end{cases}
\end{equation}
The two masking reasons are logged separately as \emph{posterior error}
and \emph{low-value non-key}; messages logged as \textsc{Unknown} receive
a zero PEC-TSM mask. Simplified mode omits the second stage, equivalently
setting $J_2=\textsc{Key}$, so that only posterior errors are masked.
\tabref{tab:pectsm-example} illustrates these categories: the erroneous
step is excluded, the subsequent diagnosis and repair are retained, and
an acknowledgment without a substantive contribution is excluded in full
mode.

\begin{table*}[h]
    \centering
    \small
    \caption{PEC-TSM judgments for a matrix-multiplication trajectory excerpt.
    Dashes indicate inapplicable or skipped entries.}
    \label{tab:pectsm-example}
    \setlength{\tabcolsep}{5pt}
    \begin{tabular}{@{}cllccc@{}}
        \toprule
        \textbf{Index} & \textbf{Role} & \textbf{Message}
        & $J_1$ & $J_2$ & $\mu_{\mathrm{PEC}}(m_i)$ \\
        \midrule
        1 & User      & Requests a matrix multiplication implementation
          & --- & --- & --- \\
        2 & Assistant & Produces code with a shape error
          & \textsc{Mask} & --- & 1 \\
        3 & Tool      & Reports a shape mismatch
          & --- & --- & --- \\
        4 & Assistant & Diagnoses and corrects the shape error
          & \textsc{Keep} & \textsc{Key} & 0 \\
        5 & Assistant & Briefly acknowledges the fix
          & \textsc{Keep} & \textsc{NotKey} & 1 \\
        \bottomrule
    \end{tabular}
\end{table*}

For $A$ eligible assistant messages in an input trajectory of $n$ messages,
full and simplified PEC-TSM require at most $2A$ and $A$ judge calls,
respectively. Providing the complete trajectory to each call incurs an
aggregate input cost of $O(An)$ in message units. Posterior-error masks,
low-value masks, and judgment failures are counted separately, allowing
the effects of evidence-based selection to be distinguished from failures
of the judging procedure.

\subsection{Supervised Fine-Tuning}
\label{sec:sft}

The right panel of \figref{fig:framework_overview} closes the loop from
experience to parameters. Trajectories recorded by the sandbox are validated,
cleaned, masked, and consumed by two supervised stages. The first stage
performs SFT on trajectories produced by stronger external policies. The second
performs reinforced fine-tuning (RFT) on the model's own hardware-verified
rollouts. Both stages optimize the same masked objective over multi-turn
trajectories, so the difference between them lies in the provenance of the data
rather than in the learning rule.

\paragraph{Corpus construction.}
A training unit is a complete research trajectory, not a final kernel paired
with its specification. Construction proceeds in three stages that act on
different objects. Session-level localization retains the access-gateway
sessions that exhibit operator-generation intent together with their full
multi-turn records. Structural normalization removes the context-compaction
artifacts that the interaction framework injects when context limits are
reached. Semantic masking then adjudicates each remaining assistant message
against the evidence that follows it, masking messages that later execution
directly refutes and messages that carry no independent decision value. A turn
becomes a supervision target if and only if it survives all three stages.

User turns, tool returns, compiler diagnostics, screening reports, and
evaluation records remain in the sequence as conditioning context throughout,
and no loss is computed on them. The model is therefore trained to produce the
actions and the analysis that follow from evidence, and not to reproduce the
environment that supplied it.

\paragraph{Training objective.}
Let $C=(m_1,\dots,m_n)$ be a normalized trajectory of $n$ messages, where
each message $m_j$ has role $\mathrm{role}(m_j)$ and occupies the set of
token positions $\mathcal P_j$ in the serialized sequence. We write $y_t$
for the token at position $t$ and $y_{<t}$ for its preceding token context.
The binary exclusion indicators $\mu_{\mathrm{RSM}}(m_j)$ and
$\mu_{\mathrm{PEC}}(m_j)$ equal one when the corresponding method masks
$m_j$ and zero otherwise. An inactive method assigns zero. We define the
message-level supervision weight as
\begin{equation}
w(m_j)=\mathbb{I}\!\left[\mathrm{role}(m_j)=\mathrm{assistant}\right]
\bigl(1-\mu_{\mathrm{RSM}}(m_j)\bigr)
\bigl(1-\mu_{\mathrm{PEC}}(m_j)\bigr),
\label{eq:supervision_weight}
\end{equation}
where $\mathbb{I}[\cdot]$ is the indicator function that equals one when
its condition holds and zero otherwise. Thus, $w(m_j)=1$ only for assistant
messages retained by both methods; user messages, tool observations, and
masked assistant messages receive weight zero. Setting $w_t=w(m_j)$ for all
$t\in\mathcal P_j$ recovers the token weight $w_t$ in \eqnref{eq:masked-sft}.
Zero-weight messages remain in the conditioning context but contribute no
direct token loss. Subsequent evidence determines these weights offline;
predicting $y_t$ still conditions only on $y_{<t}$.

Let $\lvert\mathcal P_j\rvert$ denote the number of tokens in message $m_j$,
so that the total number of supervised tokens in $C$ is
$N_{\mathrm{sup}}=\sum_{j=1}^{n} w(m_j)\lvert\mathcal P_j\rvert$.
For trajectories with $N_{\mathrm{sup}}>0$, let $\pi_\theta$ denote the
language model parameterized by $\theta$, where $\pi_\theta(y_t\mid y_{<t})$
is the conditional probability of token $y_t$ given $y_{<t}$. We minimize
the trajectory-level SFT loss $\mathcal{L}_{\mathrm{SFT}}(\theta;C)$,
defined as the average negative log-likelihood over retained assistant tokens:
\begin{equation}
\mathcal{L}_{\mathrm{SFT}}(\theta;C)
=-\frac{1}{N_{\mathrm{sup}}}\sum_{j=1}^{n} w(m_j)
\sum_{t\in\mathcal P_j}\log\pi_\theta(y_t\mid y_{<t}).
\label{eq:sft_objective}
\end{equation}
Retained assistant tokens carry equal weight, so each message's total
contribution to the loss scales with its token length $\lvert\mathcal P_j\rvert$.

Supervision covers retained assistant turns throughout the trajectory,
rather than the terminal turn alone. An accepted trajectory may include
attempts that fail compilation, numerical checks, or latency targets.
These attempts remain in context, but their assistant messages contribute
to the loss only when $w(m_j)=1$. This preserves the context needed to
learn diagnosis and repair without automatically supervising every failed
attempt.

\paragraph{Agent-level composition.}
The corpus spans two levels of the agent hierarchy. Orchestrator-level trajectories
record operator assignment, the scheduling of Ascend NPU evaluations, the comparison of
subagent returns, branch prioritization, and the redirection of search when a
branch stops yielding. Their observations are aggregated per operator, per
evaluation, and per branch. They supervise the allocation of a fixed budget
across competing tasks under a measurement protocol that the acting agent may
not invoke directly. Subagent-level trajectories record local search within one
operator's tree, covering implementation, screening, diagnosis, and revision,
with dense and mechanism-level observations. They supervise the code
transformations and the reading of per-case feedback that decide whether a
candidate compiles, validates, and improves.

The two families are complementary in content. An orchestrator-level trajectory carries
no edit-level evidence about whether a change works, and a subagent-level
trajectory carries no cross-operator comparison about where effort belongs.
Training on their mixture aligns a single model with both roles it occupies in
deployment, as the engine of the sandbox and as the engine of a coding agent.

\paragraph{Teacher trajectories.}
The corpus is generated by closed-source teacher models using the same
sandbox, task contracts, tool interface, and evaluation protocol as the
student. Supervision is therefore aligned with the interface and the
contract while remaining off-policy with respect to the student, since
the visited states reflect the teacher's choices. The stage distills
a process rather than a set of answers, and its ceiling is the teacher's
own success rate on the task distribution.

Two limitations motivate the second stage. Failed teacher trajectories
provide no verified successful solution, and teacher-visited states may
differ from those encountered by the student. Training on the student's
own hardware-verified rollouts helps address both limitations.

\subsection{Reinforced Fine-Tuning}
\label{sec:rft}

RFT retains the supervised objective in \eqnref{eq:sft_objective} and replaces the source of the trajectories.
The stage samples rollouts from the SFT model in the sandbox, verifies each
terminal kernel on the target hardware, keeps the trajectories whose outcome
satisfies the acceptance criterion, and continues SFT on the
retained set. Selection acts on complete trajectories with verified outcomes.

\paragraph{Sampling and verification.}
For each training task $x$, the SFT model generates $n$ candidate trajectories
under the task contract, with the same tools and budget rules as the recorded
corpus. Rollouts retain the model's own failures and repairs, and no
intermediate turn is selected or rewritten at sampling time. The terminal
kernel of each trajectory is evaluated for compilation, for correctness and
numerical accuracy over the full test suite, and for latency under the isolated
timing protocol.

CPU screening may be used within a rollout and as a pre-filter, but it does not
enter the acceptance decision. Correctness and performance are determined by
Ascend NPU evaluation, so a trajectory whose evaluation is incomplete, stale, or
terminated by an environment failure is rejected. Evaluating screening results
as though they were measurements would admit candidates that the hardware does
not confirm, and the acceptance rule is therefore stated on the measured
outcome.

\paragraph{Acceptance and selection.}
Let $k_{\mathrm{end}}(\tau)$ denote the terminal kernel produced by
trajectory $\tau$. We accept the trajectory only if its terminal kernel
passes hardware validation and its measured search return meets the
acceptance threshold:
\begin{equation}
  A(\tau;x)=\mathbb{I}\!\left[
    v(k_{\mathrm{end}}(\tau);x)=1
    \;\land\;
    R(k_{\mathrm{end}}(\tau);x)\ge\rho_{\mathrm{acc}}
  \right].
  \label{eq:rft_accept}
\end{equation}

For each task $x$, we retain up to $m$ accepted trajectories ranked by
measured return for RFT:
\begin{equation}
\mathcal{K}_x=\operatorname*{Top}_{m}\bigl\{\tau\in\mathcal{S}_x:
A(\tau;x)=1\bigr\},
\label{eq:rft_select}
\end{equation}
where $\mathcal{S}_x$ is the sampled pool. Trajectories are ranked by
measured return, then outcome reward model score, and finally trajectory
identifier. Let $m_{\tau,j}$ denote the $j$th message in trajectory $\tau$,
$n_\tau$ its message count, and $\mathcal P_{\tau,j}$ the token positions
of that message. We write $y_{\tau,t}$ for its token at position $t$
and $y_{\tau,<t}$ for the preceding context within the same trajectory.
Supervision weights $w(m_{\tau,j})$ follow
\eqnref{eq:supervision_weight}, with the same role and masking rules
as SFT. The RFT objective is
\begin{equation}
\mathcal L_{\mathrm{RFT}}(\theta)
=-\frac{1}{N'}
\sum_x\sum_{\tau\in\mathcal K_x}\sum_{j=1}^{n_\tau}
w(m_{\tau,j})
\sum_{t\in\mathcal P_{\tau,j}}
\log\pi_\theta(y_{\tau,t}\mid y_{\tau,<t}),
\label{eq:rft_objective}
\end{equation}
where
$N'=\sum_x\sum_{\tau\in\mathcal K_x}\sum_{j=1}^{n_\tau}
w(m_{\tau,j})\lvert\mathcal P_{\tau,j}\rvert$
is the total number of supervised tokens and must be positive for an
update. Hardware acceptance and ranking select complete trajectories;
the supervision weights determine which assistant messages within those
trajectories contribute to the loss. Measured returns affect selection
and ranking, not the token weights in the objective.
\section{Experiments}
\label{sec:experiments}

We conduct experiments to evaluate the effectiveness of our proposed
experience-driven post-training framework for Ascend C kernel generation
and optimization. We first evaluate the overall performance on \cannbench using five important metrics.
We then
conduct ablation studies to investigate the contribution of individual
components of our framework. Next, we evaluate the generalization
capability of \ascendllm on repository-level software engineering tasks
using Multi-SWE-bench. Finally, we present two representative case studies to illustrate how \ascendllm improves kernel implementations and achieves
performance gains through hardware-aware optimizations.
\subsection{Experimental Settings}
\label{sec:experimental_setup}

\paragraph{Evaluated benchmarks.}
\tabref{tab:benchmark-overview} summarizes the benchmarks used in
our experiments. \textbf{\cannbench}~\cite{gao2026cannbenchbenchmarkingagent}
is a benchmark designed to evaluate the capability of LLM-based
agents in generating and optimizing Ascend C kernels. It evaluates
generated kernels in terms of compilation, pass rate, and speedup on Ascend NPUs.
In our experiments, we use the Micro-official-tasks subset of
\cannbench~1.1.0, which consists of 16 operator tasks across four
difficulty levels (L1--L4), with 20 test cases per task,
yielding a total of 320 test cases.
\textbf{Multi-SWE-bench}~\cite{zan2025multiswebenchmultilingualbenchmarkissue}
is a multilingual benchmark designed to evaluate the capability of
LLM-based agents in resolving real-world software engineering issues.
Given an issue description and the corresponding code repository,
the agent is required to generate a patch that resolves the issue
without introducing regressions.
To assess the generalization capability of \ascendllm beyond Ascend C
kernel development, we evaluate it on the C and C++ subsets,
comprising 128 and 129 issues, respectively.

\paragraph{Evaluated metrics.}
We report five metrics on \cannbench: \emph{compilation success rate} (CSR),
the percentage of operators whose final submission compiles; \emph{pass rate}
(PR), the percentage of the 320 test cases passing accuracy verification; \emph{fully correct operators} (FCO), the number
of operators that pass every case;
\emph{speedup} (Spd.), the per-case reference-to-candidate latency ratio
averaged per operator and then across all 16 operators (including recorded
zeros); and \emph{score}, the fixed-weight composite of compilation, accuracy,
and performance summed across all 16 operators. The metric \emph{score} is defined in
\eqnref{eq:op-score}. Operators that fail to pass all 20 test cases receive a recorded
speedup of zero, so average speedup reflects both kernel efficiency and
full-pass stability. On Multi-SWE-bench, we report
the per-language issue resolution rate, defined as the percentage of issues
resolved by patches that pass task-specific verification tests. For the masking
ablation, we also track \emph{first-edit share} (FES), the average session
progress before the first edit (lower is earlier), \emph{edit tool-call share}
(ETC), the proportion of edit calls among all tool calls, and \emph{average
summary length} (ASL).

\begin{table}[h]
  \centering
  \caption{Evaluation benchmarks and the subsets used in our experiments.}
  \label{tab:benchmark-overview}
  \small
  \setlength{\tabcolsep}{4pt}
  \renewcommand{\arraystretch}{1.15}
  \begin{tabular}{
    @{}>{\raggedright\arraybackslash}p{0.23\linewidth}
    >{\raggedright\arraybackslash}p{0.22\linewidth}
    >{\raggedright\arraybackslash}p{0.33\linewidth}
    >{\raggedright\arraybackslash}p{\dimexpr0.22\linewidth-6\tabcolsep\relax}@{}
  }
    \toprule
    \textbf{Benchmark} & \textbf{Evaluated subset}
      & \textbf{Coverage} & \textbf{Metrics} \\
    \midrule
    \cannbench 1.1.0 (micro task)
      & 16 tasks; 320 test cases
      & L1--L4: 2, 6, 6, and 2 operators; 20 cases per operator
      & CSR, PR, FCO, Spd., Score \\
    \addlinespace[3pt]
    Multi-SWE-bench (C)
      & 128 issues
      & 3 repositories
      & Resolution rate \\
    \addlinespace[3pt]
    Multi-SWE-bench (C++)
      & 129 issues
      & 5 repositories
      & Resolution rate \\
    \bottomrule
  \end{tabular}
\end{table}

\paragraph{Training settings.} We initialize \ascendllm from GLM-5.3 and apply SFT followed by RFT after
session-level localization, structural normalization, and selective masking.
We train for 3 epochs using AdamW with a peak learning rate of
$5\times10^{-6}$ (cosine decay) and a global batch size of 64 on 512 Ascend
A3 NPUs via MindSpeed-LLM. Full optimization and parallelism details are provided in \tabref{tab:training_config} of Appendix~\ref{sec:app_training_details}.

\paragraph{Evaluation settings.} All evaluations run through OpenCode with fixed task budgets across
configurations. On \cannbench 1.1.0, models are served via vLLM on Ascend,
while candidate kernels are compiled, verified against the reference, and timed
on Ascend A3 NPUs under our isolated evaluation setup;
CPU screening acts solely as a diagnostic
pre-filter and never substitutes for NPU measurement. On Multi-SWE-bench, the
agent uses a 200K-token context window and 64K-token output limit; an
independent verifier replays workspace changes in a clean environment.

\subsection{Main Results}
\label{sec:exp_main}
\tabref{tab:micro16-main} compares GLM-5.3 with and without the harness
and \ascendllm with the harness. For each difficulty level, PR, speedup, and
score are averaged over that level's operators. In the Overall columns, PR is
computed over all 320 cases, speedup is averaged over the 16 operators, and
Score is the sum of the 16 operator scores. Bold marks the best value of each
metric.

\paragraph{Overall performance.}
\ascendllm with the harness achieves the highest average speedup and composite
score across all four difficulty levels while matching or surpassing the best
pass rate everywhere. Overall, it reaches 100\% CSR and passes all 320 test cases (100\% PR),
reaches a $1.30\times$ average speedup over official references, and scores
1218.95, surpassing $1\times$ average speedup at every level (L1 $2.13\times$,
L2 $1.11\times$, L3 $1.17\times$, L4 $1.40\times$). Because all three
configurations reach 100\% CSR, the performance gaps stem
entirely from numerical correctness and kernel efficiency.

\paragraph{Contribution of the harness.}
Holding GLM-5.3 fixed, adding the harness lifts overall PR from 55.31\% to
83.75\% (fully correct operators from 7 to 12), average speedup from
$0.55\times$ to $0.86\times$, and composite score from 642.50 to 1001.82.
These gains center on L2 and L3, with five operators advancing from 0\% to
100\% pass rate. However, two previously solved operators regress
(\texttt{apply\_rotary\_pos\_emb} to 35\% and \texttt{dequant\_swiglu\_quant}
to 15\%), leaving L4 pass rate nearly flat (50.00\% to 52.50\%). Thus, while the harness boosts aggregate
performance, search alone leaves correctness gaps.

\paragraph{Contribution of post-training.}
Under the identical harness, replacing GLM-5.3 with \ascendllm closes all
remaining correctness gaps and further accelerates execution, raising PR from
83.75\% to 100\%, average speedup from $0.86\times$ to $1.30\times$, and score
from 1001.82 to 1218.95. The sharpest gains appear on L4, where PR jumps from
52.50\% to 100\% (21/40 to 40/40 cases) and average speedup rises from
$0.55\times$ to $1.40\times$. Specifically, all 52 newly solved cases come
from \texttt{mla} (+19), \texttt{dequant\_swiglu\_quant} (+17, reaching
$1.45\times$ speedup), \texttt{apply\_rotary\_pos\_emb} (+13), and
\texttt{transpose} (+3), accounting for 174.61 of the 217.13-point score gain.

\begin{table*}[t!]
\caption{\cannbench results by official difficulty level for GLM-5.3 w/o harness, GLM-5.3 w/ harness, and \ascendllm w/ harness. PR is reported in \%, Spd. in $\times$, and CSR is 100\% in every cell (omitted).}
\label{tab:micro16-main}
\centering
\scriptsize
\setlength{\tabcolsep}{2.6pt}
\begin{tabular}{@{}lrrrrrrrrrrrrrrr@{}}
\toprule
\multirow{2}{*}{\textbf{Model}}
  & \multicolumn{3}{c}{\textbf{L1}}
  & \multicolumn{3}{c}{\textbf{L2}}
  & \multicolumn{3}{c}{\textbf{L3}}
  & \multicolumn{3}{c}{\textbf{L4}}
  & \multicolumn{3}{c}{\textbf{Overall}} \\
\cmidrule(lr){2-4}
\cmidrule(lr){5-7}
\cmidrule(lr){8-10}
\cmidrule(lr){11-13}
\cmidrule(lr){14-16}
  & \textbf{PR} & \textbf{Spd.} & \textbf{Score}
  & \textbf{PR} & \textbf{Spd.} & \textbf{Score}
  & \textbf{PR} & \textbf{Spd.} & \textbf{Score}
  & \textbf{PR} & \textbf{Spd.} & \textbf{Score}
  & \textbf{PR} & \textbf{Spd.} & \textbf{Score} \\
\midrule
GLM-5.3 w/o harness
  & \textbf{100.00} & 1.70 & 83.60
  & 47.50 & 0.35 & 32.87
  & 50.00 & 0.48 & 36.47
  & 50.00 & 0.20 & 29.65
  & 55.31 & 0.55 & 642.50 \\

GLM-5.3 w/ harness
  & \textbf{100.00} & 1.81 & 84.22
  & 89.17 & 0.60 & 61.10
  & 83.33 & 0.92 & 62.82
  & 52.50 & 0.55 & 44.93
  & 83.75 & 0.86 & 1001.82 \\

\rowcolor{blue!15} 
\ascendllm w/ harness
  & \textbf{100.00} & \textbf{2.13} & \textbf{87.12}
  & \textbf{100.00} & \textbf{1.11} & \textbf{73.20}
  & \textbf{100.00} & \textbf{1.17} & \textbf{75.77}
  & \textbf{100.00} & \textbf{1.40} & \textbf{75.44}
  & \textbf{100.00} & \textbf{1.30} & \textbf{1218.95} \\
\bottomrule
\end{tabular}
\end{table*}

\FloatBarrier

\subsection{Ablation Studies}
\label{sec:exp_ablation}
We conduct controlled ablations on post-training stages, recursive
self-improvement, and selective trajectory masking, using the same evaluation
settings as Section~\ref{sec:experimental_setup}.

\subsubsection{Effect of Training Methods}
\label{sec:exp_train}

\tabref{tab:micro16-train} compares the base GLM-5.3, SFT, and
\ascendllm (SFT+RFT) checkpoints under OpenCode without the harness. All
three compile all 16 operators, so the comparison focuses on correctness and
performance. After SFT, the pass rate rises from 55.31\% to 63.13\% and
average speedup from $0.55\times$ to $0.71\times$, while some operators
still fall short of 100\%. After RFT, the checkpoint reaches 81.25\% PR and
scores 865.60, a gain of 58 cases and 136.47 composite points over SFT.
Average speedup drops from $0.71\times$ to $0.57\times$ because some
operators compile successfully but receive no performance score, which
lowers the average. SFT achieves the highest average speedup; \ascendllm yields the
highest PR and composite score.

\begin{table*}[h]
\caption{Training-stage \cannbench results for GLM-5.3, GLM-5.3+SFT, and \ascendllm under OpenCode without the harness. CSR is 100\% for all rows and is omitted.}
\label{tab:micro16-train}
\centering
\small
\begin{tabular*}{\textwidth}{@{\extracolsep{\fill}}lccc@{}}
\toprule
\textbf{Model} & \textbf{PR(\%)} & \textbf{Spd.($\times$)} & \textbf{Score} \\
\midrule
GLM-5.3     & 55.31 & 0.55 & 642.50 \\
GLM-5.3+SFT & 63.13 & \textbf{0.71} & 729.13 \\
\ascendllm  & \textbf{81.25} & 0.57 & \textbf{865.60} \\
\bottomrule
\end{tabular*}
\end{table*}

\FloatBarrier

\subsubsection{Effect of Recursive Self-Improvement}
\label{sec:exp_rsi}

\begin{figure*}[h]
  \centering
  \includegraphics[width=\textwidth]{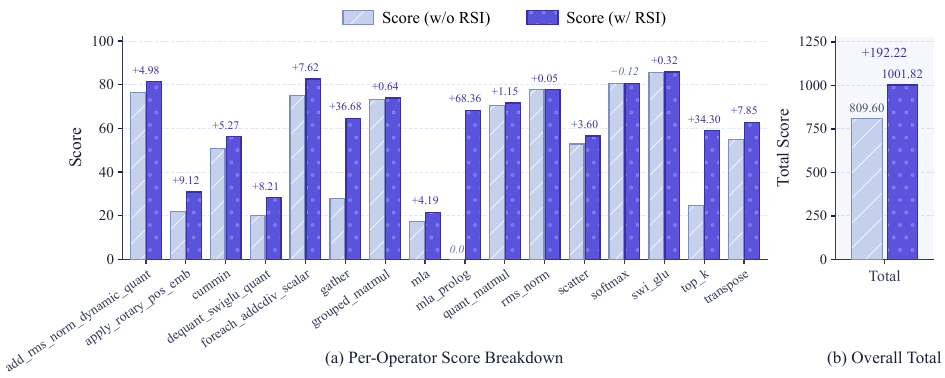}
  \caption{Composite scores w/o and w/ RSI in the GLM-5.3 harness, showing (a) per-operator breakdown and (b) overall total.}
  \label{fig:micro16-rsi}
\end{figure*}

\figref{fig:micro16-rsi} compares the GLM-5.3 harness with and without RSI.
Enabling RSI raises the composite score from 809.60 to
1001.82, improving 15 of the 16 operators with only one regression and yielding
the largest gain on \texttt{mla\_prolog} (+68.36). This gain accounts for
approximately 35.6\% of the composite increase of 192.22 points, and comes from
the pass rate rising from $0/20$ to $20/20$.

The success on \texttt{mla\_prolog} is a concrete realization of RSI.
RSI accumulates validated experience from successful operators in the
skill library and reuses it when the current task encounters difficulties
during execution. This cross-task experience helps the agent resolve those
difficulties on \texttt{mla\_prolog}. By updating skills and redirecting search, RSI broadens exploration within a fixed budget, helping the agent escape local optima and reach operators a static skill library leaves unsolved.

\FloatBarrier

\subsubsection{Effect of Selective Trajectory Masking}
\label{sec:exp_mask}

\tabref{tab:micro16-mask} compares the masked and unmasked checkpoints.
With masking, fully correct operators (FCO)
increase from 6 to 13. The masked checkpoint reaches 81.25\% PR (up from
47.19\%), average speedup rises from $0.50\times$ to $0.57\times$, and the
composite score increases from 580.75 to 865.60. Masking also changes
session-editing behavior: the average first-edit share (FES) drops from 47.50\% to
34.30\%, the edit tool-call (ETC) share rises from 9.40\% to 11.60\%, and the average
summary length (ASL) grows from 3{,}931 to 4{,}171 tokens. Because retrospective
summaries are masked from the loss, training focuses supervision on
actionable edits and optimization steps, leading the model to edit earlier
and devote more tool calls to code edits rather than redundant reads.

\begin{table*}[!hb]
\caption{Benchmark outcomes and session editing metrics for \ascendllm w/ mask and \ascendllm w/o mask under OpenCode without the harness.}
\label{tab:micro16-mask}
\centering
\small
\setlength{\tabcolsep}{3.8pt}
\begin{tabular*}{\textwidth}{@{\extracolsep{\fill}}lcccc|ccc@{}}
\toprule
\textbf{Model} & \textbf{FCO} & \textbf{PR (\%)} & \textbf{Spd. ($\times$)} & \textbf{Score} & \textbf{FES (\%)} & \textbf{ETC (\%)} & \textbf{ASL} \\
\midrule
\ascendllm w/o mask & 6/16 & 47.19 & 0.50 & 580.75 & 47.50 & 9.40 & 3{,}931 \\
\ascendllm w/ mask & \textbf{13/16} & \textbf{81.25} & \textbf{0.57} & \textbf{865.60} & \textbf{34.30} & \textbf{11.60} & \textbf{4{,}171} \\
\bottomrule
\end{tabular*}
\end{table*}

\FloatBarrier

\subsection{Generalization of \ascendllm}
\label{sec:exp_generalization}

We evaluate \ascendllm on the C and C++ subsets of Multi-SWE-bench to test
whether Ascend~C post-training generalizes beyond kernel development. These
tasks come from
real repository issues; solving them requires understanding existing code,
localizing defects, writing patches, and passing both issue-specific and
regression tests. As shown in \tabref{tab:mswe-c-cpp-results}, \ascendllm
raises the C++ resolution rate from 55.81\% (72/129) to 58.91\% (76/129),
resolving four more tasks (+3.1 percentage points). On C, it improves from
47.66\% (61/128) to 48.44\% (62/128).

This positive transfer reflects shared programming foundations and reusable
agentic workflows. Ascend~C shares control flow, pointer arithmetic,
memory-access semantics, data layouts, type conversions, and boundary
reasoning with C and C++. Moreover, its class and templated tensor interfaces
closely mirror C++, aligning with the larger gain on MSWE-C++. Long-horizon
post-training also strengthens iterative diagnosis, repair, and validation
from compiler and test feedback. Overall, these results provide initial evidence of positive transfer beyond
Ascend~C kernel development.

\begin{table*}[!hb]
\centering
\caption{Performance on Multi-SWE-bench (C/C++), measured by issue resolution rate.}
\label{tab:mswe-c-cpp-results}
\small
\begin{tabular*}{\textwidth}{@{\extracolsep{\fill}}lcc@{}}
\toprule
\textbf{Model} & \textbf{MSWE-C} & \textbf{MSWE-C++} \\
\midrule
GLM-5.3 & 47.66\% & 55.81\% \\
\ascendllm & \textbf{48.44\%} & \textbf{58.91\%} \\
\bottomrule
\end{tabular*}
\end{table*}

\FloatBarrier

\subsection{Case Study}
\label{sec:exp_case}

The following case studies trace how \ascendllm diagnoses and optimizes two
representative Ascend~C kernels in a single targeted revision. In each case,
\ascendllm inspects source-level data dependencies alongside simulated
pipeline occupancy traces to pinpoint the scheduling bottleneck, applies a
distinct structural fix, and verifies the change on paired code fragments and
execution timelines. The two kernels exercise two distinct mechanisms:
QuantMatMul achieves on-chip $B$-panel reuse by copying each panel once and
reordering tile ownership across the $M$ tiles that share it; SwiGLU
completes ping-pong double buffering by assigning per-slot multiplier
buffers and prefetching both next-tile inputs. Complete pipeline traces
appear in Appendix~\ref{sec:app:kernel-case-studies}.

\subsubsection{QuantMatMul Case Study}
\label{sec:exp_case_quantmatmul}

QuantMatMul multiplies int8 matrices and applies a dequantization epilogue. On
the representative int8 input of shape $M{=}1024$, $N{=}2048$, $K{=}2048$
(i.e., $1024{\times}2048{\times}2048$), computation is tiled at
$128{\times}128$, so each 128-column panel of $B$ (shape $2048{\times}128$) is
shared by eight $M$ tiles.

\begin{figure*}[h]
    \centering
    \includegraphics[width=\textwidth]{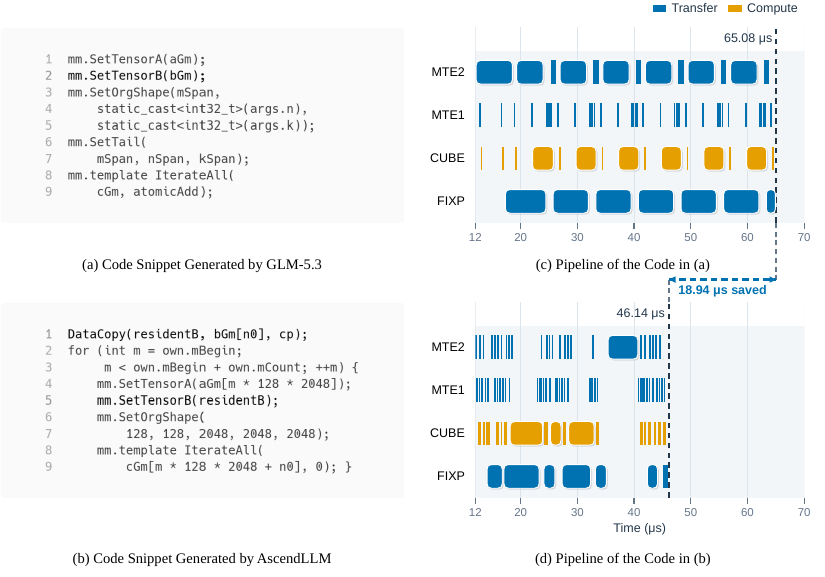}
    \caption{Code snippets and execution timelines of the QuantMatMul operator.
Solid bars represent actual transfer or compute occupancy, and gaps mark engine idle time.}
    \label{fig:quant_matmul}
\end{figure*}

In the original Cube kernel, both $A$ and $B$ remain in global memory and
every tile invokes \verb|SetTensorB(bGm)|, which reloads $B$ from global
memory on each tile. A core-strided task order further assigns consecutive
tiles on the same core to different $N$ panels, which prevents cross-tile
reuse of $B$ and stalls the Cube engine on every tile
while MTE2 fetches another full panel.

Reading the tile-dispatch loop alongside panel~(c) of
\figref{fig:quant_matmul}, the trace shows repeated MTE2 transfers of $B$
and associated Cube stalls. Because eight $M$ tiles share each
$2048{\times}128$ panel of $B$, the optimization opportunity is on-chip
resident-panel reuse rather than tile prefetching: aligning tile ownership
with $N$ panels enables a single panel load to serve multiple consecutive
$M$ tiles.

\ascendllm therefore reassigns core ownership so that the kernel groups the
output tiles assigned to each core by $B$ panel and processes each group
consecutively. It copies each $2048{\times}128$ panel once into an on-chip
$B$ buffer, and reuses the resident buffer across every $M$ tile of that
panel. Each output tile still loads its corresponding block of $A$ from
global memory, while the integer GEMM and vector epilogue remain unchanged.

The code excerpts and cropped pipeline traces in \figref{fig:quant_matmul}
correspond directly. In the GLM-5.3 kernel, \verb|mm.SetTensorB(bGm)|
(panel~(a), line~2) reloads $B$ from global memory on every tile, which
matches the long, repeated MTE2 transfer bars in panel~(c). In the
\ascendllm kernel, \verb|DataCopy(residentB, bGm[n0], cp)| (panel~(b),
line~1) copies each $N$ panel once into on-chip memory, and
\verb|mm.SetTensorB(residentB)| (panel~(b), line~5) reuses that resident
buffer across the loop's $M$ tiles.
Panel~(d) shows the resulting short $A$ transfers and the later long panel
copy; the first panel load ends immediately after the cropped window begins,
and both loads are visible in the complete timeline of
\figref{fig:quant_matmul_full}.

Paired simulated execution shows substantial gains across every stage of the
Cube pipeline. Maximum simulated execution time across all cores drops from
$65.50$ to $46.36\,\mu\mathrm{s}$ (approximately $29.2\%$). The illustrated
Cube core executes seven tiles, $56$ MMAD instructions, and seven
writebacks. MTE2 transfer occupancy falls from $51.88$ to
$26.90\,\mu\mathrm{s}$, with long global-memory copies confined to the two
panel loads and remaining MTE2 traffic consisting of short $A$ transfers. The
MMAD count ($56$) and L1-to-L0 load count ($504$) remain identical on both
sides, while Cube wait time drops from $31.13$ to $16.69\,\mu\mathrm{s}$
because computation no longer stalls at each tile boundary for a fresh $B$
load. FIXP performs seven writebacks in both versions, while its occupancy
decreases from $41.91$ to $22.58\,\mu\mathrm{s}$. The one-core span shrinks from $65.08$ to $46.14\,\mu\mathrm{s}$,
saving~$18.94\,\mu\mathrm{s}$.

\FloatBarrier

\subsubsection{SwiGLU Case Study}
\label{sec:exp_case_swiglu}

SwiGLU applies a SiLU activation to a gate input and multiplies the result by
a second multiplier input. On the representative FP16 input of flattened shape
$3003{\times}1012$, the kernel tiles the workload across vector cores and
relies on ping-pong buffering across two on-chip slots so that preparation of
the next tile can overlap vector computation on the current tile.

In the original implementation, ping-pong buffering is incomplete: the kernel
alternates gate and output buffers across the two slots, but shares a single
multiplier buffer across consecutive tiles. Because the next tile's multiplier
load has to wait until the current tile finishes its last read of that shared
buffer, tile preparation stalls behind vector execution and serializes
consecutive tiles.

\begin{figure*}[!t]
    \centering
    \includegraphics[width=\textwidth]{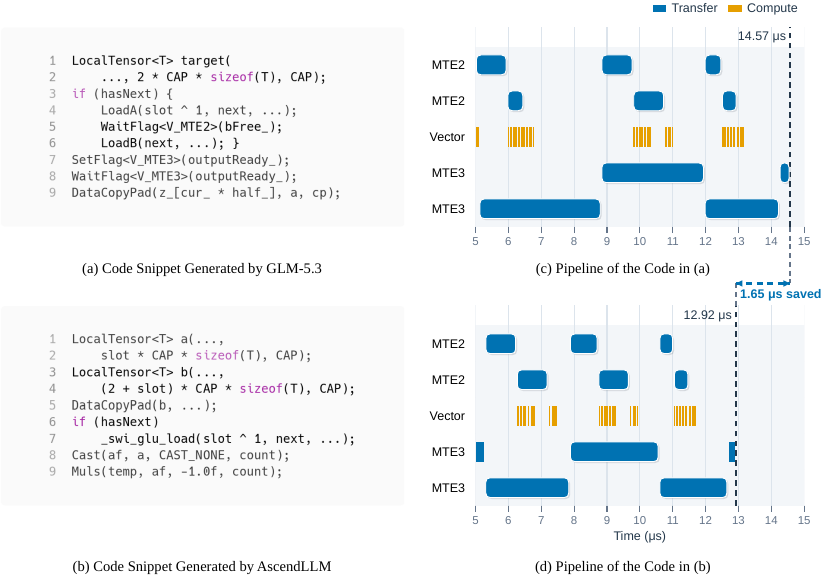}
    \caption{Code snippets and execution timelines of the SwiGLU operator.
Solid bars represent actual transfer or compute occupancy, and gaps mark engine idle time.}
    \label{fig:swiglu_code}
\end{figure*}

Inspecting the kernel's source dependencies together with panel~(c) of
\figref{fig:swiglu_code}, \ascendllm traces the long inter-tile stall directly to
this shared multiplier buffer. Freeing the next-tile multiplier load from the
current tile's consumption creates a clear opportunity to complete the
ping-pong schedule without changing the arithmetic or exceeding the on-chip
capacity budget.

To resolve the bottleneck, \ascendllm allocates a dedicated on-chip multiplier
buffer for each ping-pong slot and prefetches both next-tile inputs before the
current SiLU activation. Each input retains its own readiness condition, while
output-store completion continues to guard subsequent reuse of the entire
slot. The revised schedule stays within the on-chip capacity budget and
preserves the exact arithmetic order and output rounding.

The scheduling fragments and cropped pipeline traces in
\figref{fig:swiglu_code} align these code edits with the execution
timelines. In the GLM-5.3 kernel, the next multiplier load waits on
\verb|WaitFlag<V_MTE2>(bFree_)| before issuing \verb|LoadB(next, ...)|
(panel~(a), lines~5--6). In the \ascendllm kernel, each slot receives its
own multiplier buffer \verb|b| at byte offset \verb|(2 + slot) * CAP * sizeof(T)| (panel~(b),
lines~3--4), and whenever a subsequent tile exists,
\verb|_swi_glu_load(...)| is issued ahead of the current SiLU activation
(panel~(b), lines~6--7). In
panel~(c) of \figref{fig:swiglu_code}, a long stall separates consecutive
tiles, and a later tile's gate load begins as an earlier pong store
completes; in panel~(d), that interval shrinks and the later tiles pack
earlier.

Paired simulated execution confirms the schedule improvement. The first
next-tile multiplier load drops from $2.719$ to $0.477\,\mu\mathrm{s}$. Across
all cores, maximum simulated execution time decreases from $14.86$ to
$13.35\,\mu\mathrm{s}$. On the
single core visualized in panels~(c) and~(d) of \figref{fig:swiglu_code},
the instruction span decreases from $14.57$ to
$12.92\,\mu\mathrm{s}$.

\FloatBarrier

\section{Related Work}
\label{sec:related_work}

Recent studies on large language model (LLM)-based kernel development have evolved along four interconnected technical directions: hardware-specific code generation, compiler- and abstraction-based optimization, post-training and experience reuse paradigms, and benchmarking with executable environments. In this section, we review the main technical trajectories across these areas.

\subsection{LLMs for Kernel Generation}

Recent coding-oriented LLMs, including Qwen3-Coder-Next~\cite{cao2026qwen3codernext} and the GLM-5 family~\cite{glm5team2026glm5}, have advanced code generation toward agentic software development, with capabilities in long-horizon reasoning, tool use, and executable feedback. 
Applying LLMs to hardware kernel generation introduces distinct domain requirements, as kernels must explicitly control execution models, memory hierarchies, data movement, and architecture-specific programming interfaces. Motivated by these domain-specific characteristics, recent work explores adapting LLMs specifically for accelerator programming, such as AscendKernelGen~\cite{cao2026ascendkernelgen} for Ascend NPU kernels.

\subsection{Compiler-Based Kernel Optimization}

Traditional kernel optimization relies on compiler-based scheduling and expert-designed implementations. Halide~\cite{halide2013}, TVM~\cite{chen2018tvm}, and Ansor~\cite{zheng2020ansor} explore optimization spaces through scheduling and automated search. Meanwhile, Triton~\cite{tillet2019triton} provides a GPU kernel programming language, MLIR~\cite{lattner2021mlir} offers extensible compiler infrastructure, and NVIDIA CUTLASS~\cite{thakkar2023cutlass} provides highly optimized CUDA C++ template implementations.

Recent studies further explore LLM-based kernel generation through higher-level programming abstractions. AscendCraft~\cite{wen2026ascendcraft} introduces an Ascend-specific domain-specific language (DSL) and constraint-driven translation into native Ascend C, while TileCas~\cite{xiao2026tilecas} enables coding agents to explore and optimize kernels across multiple abstraction levels. These representation- and search-level approaches improve the controllability of kernel generation, complementing model-centric methods that acquire hardware-specific expertise through data and post-training.

\subsection{Post-Training and Experience Reuse}

On GPU platforms, recent studies have explored domain-specific supervision and execution-guided post-training. KernelLLM~\cite{fisches2025kernelllm} learns from paired PyTorch--Triton samples, while ConCuR~\cite{kong2025concur} incorporates reasoning traces into curated PyTorch--CUDA kernel data. DRTriton~\cite{guo2026drtriton} combines synthetic program generation with curriculum reinforcement learning, while AutoTriton~\cite{li2025autotriton} and TritonRL~\cite{woo2026tritonrl} combine supervised fine-tuning with execution-guided reinforcement learning. For iterative optimization, Kevin~\cite{baronio2026kevin} and Dr. Kernel~\cite{liu2026drkernel} explore multi-turn reinforcement learning for CUDA and Triton kernels, respectively. CUDA Agent~\cite{dai2026cudaagent} uses rejection fine-tuning for actor initialization before multi-turn PPO, whereas MusaCoder~\cite{cheng2026musacoder} applies diversity-preserving rejection fine-tuning after SFT and before subsequent reinforcement learning. Kernel-Smith~\cite{du2026kernelsmith} further converts long-horizon optimization trajectories into step-level supervision and reinforcement learning signals.

On Ascend NPU platforms, AscendKernelGen~\cite{cao2026ascendkernelgen} constructs multi-source Ascend-CoT data from documentation-based reasoning, real-world kernel implementations, and general reasoning chains, followed by SFT and execution-based Direct Preference Optimization (DPO). ATRL~\cite{zhou2026atrl} further explores long-horizon GRPO for Ascend Triton kernels. Complementary agent-centric approaches, including AscendOptimizer~\cite{wu2026ascendoptimizer}, EvoKernel~\cite{zheng2026evokernel}, AscendEvolve~\cite{chen2026ascendevolve}, and ForgeKernel~\cite{chen2026forgekernel}, investigate hardware-validated experience accumulation, value-driven memory, knowledge-guided search, and cross-run architectural knowledge reuse.

\subsection{Benchmarking and Execution Environments}

Evaluating LLM-generated kernels requires assessing compilation success, functional correctness, and hardware performance. KernelBench~\cite{ouyang2025kernelbench} and TritonBench~\cite{li-etal-2025-tritonbench} establish systematic evaluation frameworks for GPU and Triton kernel generation, while MultiKernelBench~\cite{wen2025multikernelbenchmultiplatformbenchmarkkernel} extends evaluation across heterogeneous accelerators. On Ascend platforms, NPUKernelBench~\cite{cao2026ascendkernelgen} and \cannbench~\cite{gao2026cannbenchbenchmarkingagent} provide hardware-grounded evaluation. Recent benchmarks further explore complementary aspects: KernelBench-X~\cite{wang2026kernelbenchxcomprehensivebenchmarkevaluating} studies category-dependent correctness and efficiency, SOL-ExecBench~\cite{lin2026solexecbenchspeedoflightbenchmarkingrealworld} evaluates performance against hardware limits, and FastKernels~\cite{oliaro2026fastkernelsbenchmarkinggpukernel}, Atrex-Bench~\cite{yang2026llmgeneratedgpukernelsproductionready}, and RealisticTritonBench~\cite{huang2026realistictritonbenchbenchmarktritonkernelgeneration} emphasize production-aligned workloads and end-to-end evaluation. KernelGenBench~\cite{zang2026kernelgenbenchllmsagentswrite} further examines multi-source generation and cross-chip portability of Triton kernels. Meanwhile, KernelGYM~\cite{liu2026drkernel} supports multi-turn interaction collection and long-horizon reinforcement learning on GPUs, while LiveCANNBench~\cite{wang-etal-2026-livecannbench} extends evaluation to software-engineering tasks across the CANN stack.
\section{Conclusion}
\label{sec:conclusion}

We present an experience-driven post-training framework to build
\ascendllm, a domain-specific LLM for Ascend C kernel
generation and optimization.
Our framework captures, reuses, and internalizes long-horizon development experience in a closed loop. 
It combines three components: a world sandbox that generates kernels and trajectories, a recursive self-improvement mechanism that evolves kernel skills
and meta-skills, and an agentic post-training pipeline that builds \ascendllm via selective trajectory masking, SFT, and RFT.
Evaluated on Ascend A3 NPUs across 16 \cannbench operators
covering 320 test cases, \ascendllm within our harness outperforms
GLM-5.3 by improving the pass rate from 55.31\% to 100\%, the average
speedup from $0.55\times$ to $1.30\times$, and the composite score from
642.50 to 1218.95.
Ablations confirm that both experience reuse and experience internalization contribute substantial and complementary gains. 
Moreover, \ascendllm preserves general coding ability and transfers positively to Multi-SWE-bench, 
raising the C++ resolution rate over GLM-5.3 from 55.81\% to 58.91\%. 
In future work, we will further improve \ascendllm and extend
our framework to a wider range of Ascend C kernels and hardware platforms.

\section*{Author List}
\label{app:author-list}

This work was initiated and led by the Huawei Code Model Team, in collaboration with the CANNBot Project Team at Huawei, Harbin Institute of Technology (Shenzhen), and Sun Yat-sen University. The complete list of authors is as follows (authors are listed alphabetically by their first names):

Bin Wang, Bin Yu, Bing Wang, Chao Gao, Chongjian Yue, Chunsheng Deng, Dewu Zheng, Dongxu Wang, Ensheng Shi, Haoyang Xie, Hongtao Yu, Jian Dong, Jiarui Yang, Jingyuan Tan, Jinpeng Huang, Meishan Zhang, Mian Wu, Pan Qin, Peiming Guo, Qidong Zhang, Runqing Tang, Yangqing Fu, Yanlin Wang, Yuchi Ma, Yuna Xu, Zhaojie Hou, Zheng Zhu, Zhihang Lu, Zhihong Zhu, Ziwen Xie, Zixiang Lu

{
\bibliographystyle{unsrtnat}
\bibliography{references/custom}
}

\appendix

\label{sec:appendix}

\newpage
\section{Training and Optimization Details}
\label{sec:app_training_details}

\tabref{tab:training_config} lists the optimization and parallelism settings.
All parameters of the base model are updated. The learning rate rises linearly
from zero to its peak over the first 5 iterations and then follows a cosine
decay to its floor, while the weight decay is held constant throughout training.
Gradients are clipped by global L2 norm, with the norm computed in FP32 and
reduced across the model-parallel groups. Training runs in mixed precision, with
BF16 computation and FP32 weights. A micro-batch of one sequence is accumulated
over 64 steps, which yields a global batch size of 64 under a data-parallel size
of one.

\begin{table}[h]
\centering
\small
\caption{Optimization and parallelism settings for post-training.}
\label{tab:training_config}
\begin{tabular}{@{}l c@{}}
\toprule
\textbf{Setting} & \textbf{Value} \\
\midrule
Base model & GLM-5.3, full-parameter update \\
Optimizer & AdamW, $\beta_1=0.9$, $\beta_2=0.999$, $\epsilon=10^{-8}$ \\
Weight decay & $10^{-2}$, constant \\
Peak / minimum learning rate & $5\times10^{-6}$ / $1\times10^{-7}$ \\
Schedule & cosine decay \\
Warmup & 5 iterations, linear from 0 \\
Gradient clipping & global L2 norm, threshold 1.0 \\
Precision & mixed, BF16 computation with FP32 weights \\
Micro-batch size & 1 \\
Gradient accumulation & 64 \\
Global batch size & 64 \\
Epochs & 3 \\
Training framework & MindSpeed-LLM \\
Tensor parallelism (TP) & 2 \\
Pipeline parallelism (PP) & 8 \\
Context parallelism (CP) & 32 \\
Expert parallelism (EP) & 64 \\
Expert tensor parallelism (ETP) & 1 \\
Data parallelism (DP) & 1 \\
\bottomrule
\end{tabular}
\end{table}

\section{Recursive Self-Improvement: Consolidation and Capacity Control}
\label{sec:app:skillRSI}

If a skill already reproduces a contributed result, we add the trajectory
to its evidence $e$. New limits or counterexamples update its conditions
or strategy.
A new entry must show repeated benefits on
applicable tasks outside its source cases, without correctness degradation.
Task targets, weights, and the minimum useful gain are fixed before testing.
Candidates with insufficient evidence remain pending.

Before archiving a skill, we test the library without it to confirm that
supported targets are still met and correctness and latency remain within
predefined limits.
Rarely used repair skills are checked on their applicable inputs and past
failures. Verified platform constraints remain protected.
Skills using the same procedure may be merged into a parameterized skill,
but the result must preserve their conditions and pass each parent's
support cases, boundary tests, and counterexamples, together with checks
on affected dependencies and combinations.
We check whether the agent can apply the merged instructions on tasks covered by each parent skill.

Let $r$ index RSI rounds and $\mathcal S_r$ denote the active library
available for routine retrieval.
The active library has fixed limits on skill count and token cost,
\begin{equation}
    |\mathcal S_{r+1}|\leq N_{\max},
    \qquad
    \sum_{\sigma\in\mathcal S_{r+1}}\ell(\sigma)\leq L_{\max},
    \label{eq:skillrsi-capacity}
\end{equation}
where each independently retrievable decision counts as one skill, and
$\ell(\sigma)$ includes its conditions, strategy, and retrieval metadata.
We count decisions and tokens separately even when several strategies share a file.
Space is reserved for foundational knowledge.
When the library is full, a candidate can enter only after a validated
revision, merge, or replacement frees space.
Among valid alternatives, we prefer greater added benefit and shorter
instructions.
Pending candidates have separate size and retention limits. Full
trajectories and archived versions have a separate storage budget and
can be reconsidered when new evidence arrives.

Accepted updates log their applicability conditions, supporting evidence, source code, parent versions, comparative evaluations, and meta-skill versions. Conflicting procedures are evaluated under matched conditions, with identical capacity limits enforced across conditional variants. Active trajectories maintain fixed skill versions except at recorded update points, consulting pending or archived entries on demand. Across users, related tasks and descendant runs remain grouped within the same data partition, and all coverage claims are strictly bounded by tested cases.

\FloatBarrier

\section{Additional Kernel-Development Case Studies}
\label{sec:app:kernel-case-studies}

\begin{figure*}[ht]
    \centering
    \includegraphics[width=\textwidth]{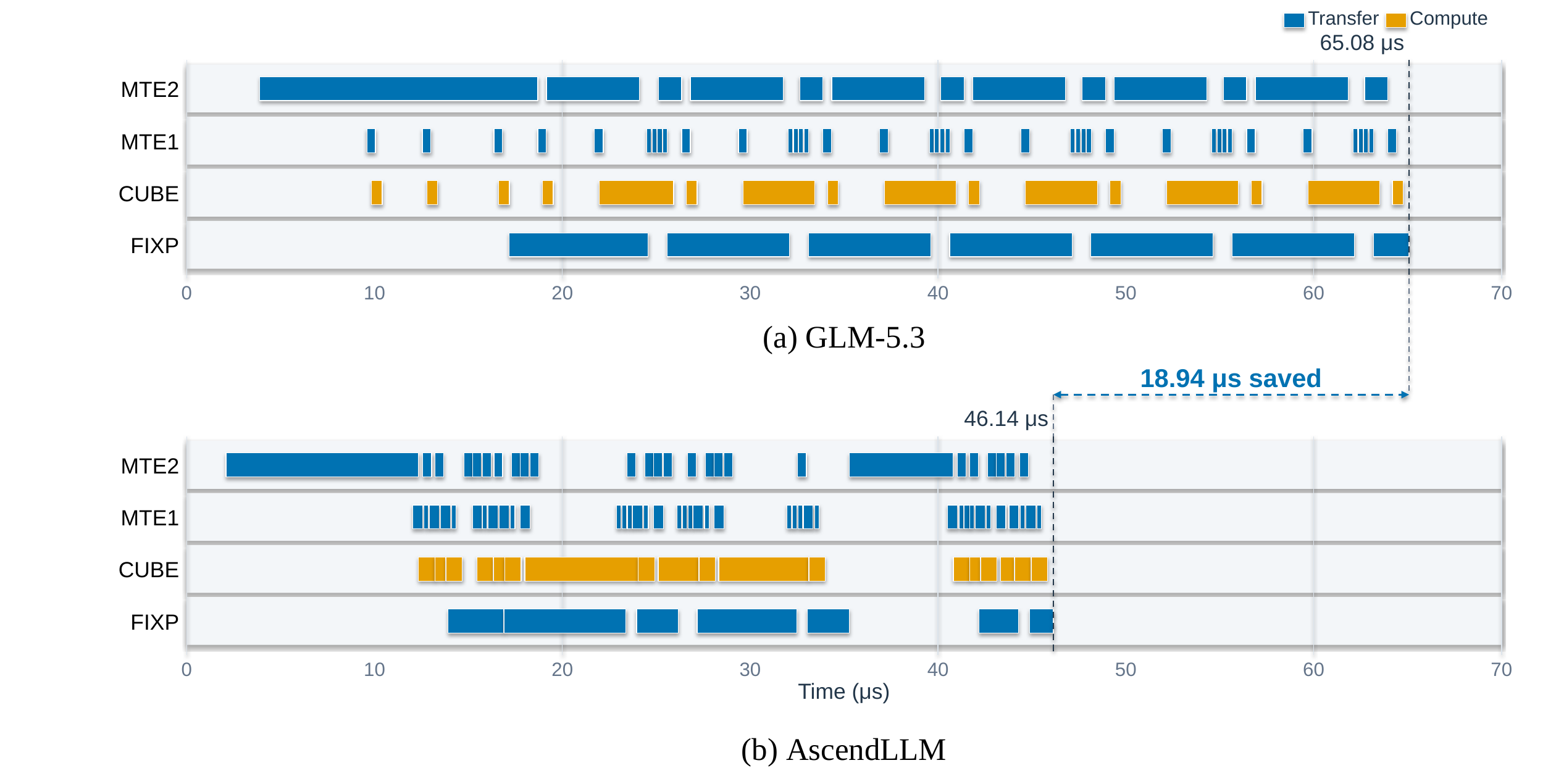}
    \caption{Complete pipeline of the QuantMatMul operator: (a) GLM-5.3; (b) \ascendllm.}
    \label{fig:quant_matmul_full}
    \vspace{0.8em}
    \includegraphics[width=\textwidth]{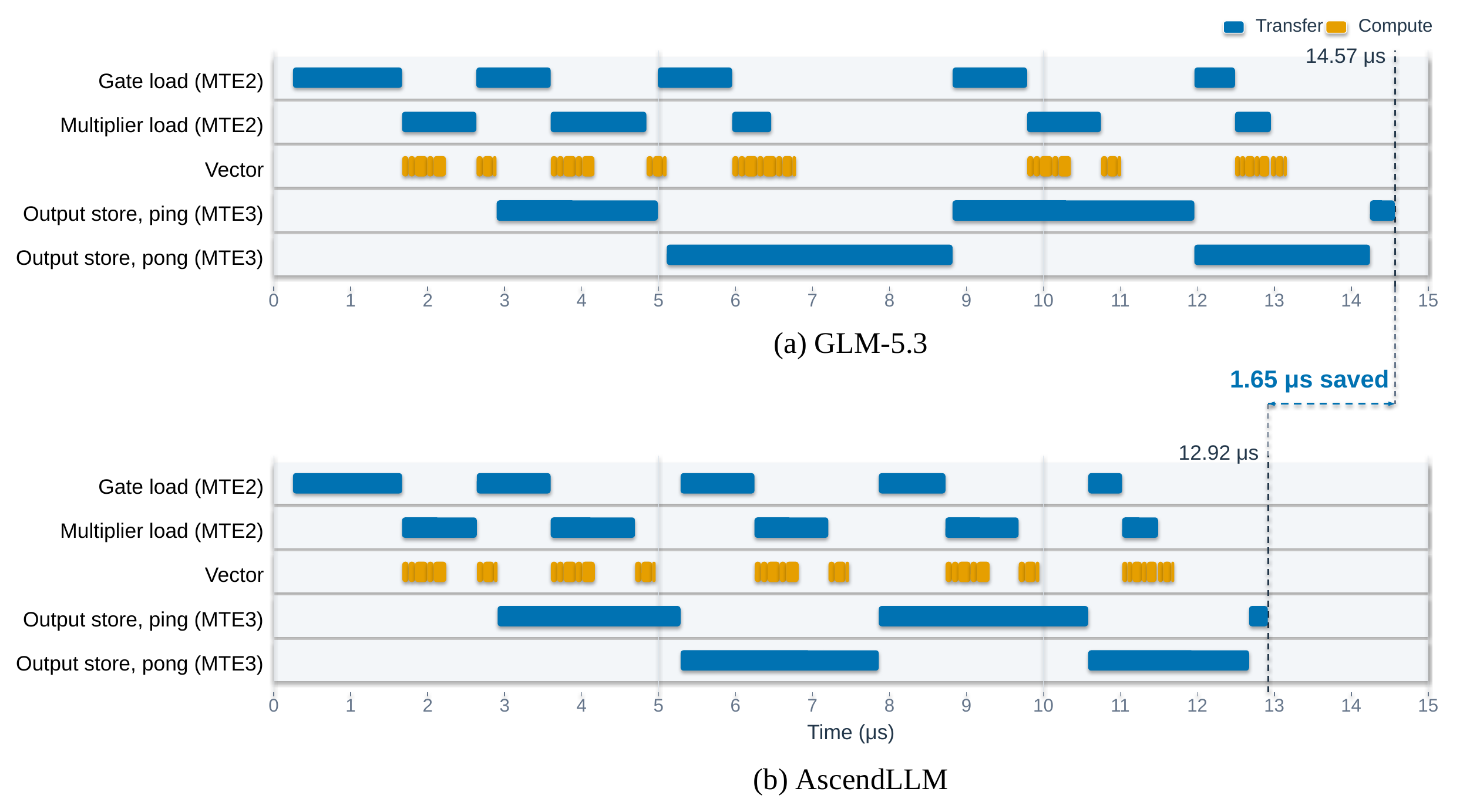}
    \caption{Complete pipeline of the SwiGLU operator: (a) GLM-5.3; (b) \ascendllm.}
    \label{fig:pipeline}
\end{figure*}

\figref{fig:quant_matmul_full} and \figref{fig:pipeline} show the
complete pipelines of QuantMatMul and SwiGLU after applying \ascendllm,
complementing the cropped traces in Section~\ref{sec:exp_case}.

\figref{fig:quant_matmul_full} compares the QuantMatMul Cube pipeline
before and after the revision. In the GLM-5.3 trace, long MTE2 transfers
repeat throughout the run because each tile reloads a $2048\times128$
panel of $B$ from global memory, and Cube compute is broken by idle gaps
at tile boundaries while those loads complete. The illustrated core
executes seven tiles, with $56$ MMAD instructions and seven FIXP
writebacks, and the span is $65.08\,\mu\mathrm{s}$. In the \ascendllm
trace, only two long MTE2 copies remain (the two on-chip resident panel
loads), and the rest of the MTE2 traffic consists of short $A$ transfers.
MTE2 occupancy falls from $51.88$ to $26.90\,\mu\mathrm{s}$. Cube wait
time drops from $31.13$ to $16.69\,\mu\mathrm{s}$ because computation no
longer stalls at each tile boundary for a fresh $B$ load, and FIXP
writeback occupancy decreases from $41.91$ to $22.58\,\mu\mathrm{s}$.
The MMAD count and the L1-to-L0 load count remain unchanged at $56$ and
$504$, respectively, so the shorter span comes from a tighter schedule
rather than reduced arithmetic. Cube compute and FIXP writebacks
therefore occupy tighter blocks and finish earlier, reducing the span to
$46.14\,\mu\mathrm{s}$ and saving $18.94\,\mu\mathrm{s}$. Across all
cores, the maximum simulated execution time decreases from $65.50$ to
$46.36\,\mu\mathrm{s}$ (approximately $29.2\%$).

\figref{fig:pipeline} compares the SwiGLU vector pipeline on the five
tracks of gate load (MTE2), multiplier load (MTE2), vector compute, and
the ping and pong output stores (MTE3). In the GLM-5.3 trace, a long idle
interval separates consecutive vector bursts: the kernel shares a single
multiplier buffer across tiles, so the next-tile multiplier load, and then
the following gate load, can start only after the current tile releases
that buffer. The illustrated span is $14.57\,\mu\mathrm{s}$. In the
\ascendllm trace, each ping-pong slot has a dedicated multiplier buffer,
so these loads move forward to overlap the preceding tile and the current
SiLU activation. The first next-tile multiplier load drops from $2.719$
to $0.477\,\mu\mathrm{s}$, the vector bursts pack more tightly, and the
alternating MTE3 stores finish earlier, shrinking the span to
$12.92\,\mu\mathrm{s}$ and saving $1.65\,\mu\mathrm{s}$. Across all
cores, the maximum simulated execution time decreases from $14.86$ to
$13.35\,\mu\mathrm{s}$; a reversed-order repeat decreases from $14.90$
to $14.23\,\mu\mathrm{s}$, while a shorter case changes from $3.61$ to
$3.65\,\mu\mathrm{s}$.

\end{document}